\documentclass[letterpaper,10pt,conference]{ieeeconf}
\IEEEoverridecommandlockouts
\usepackage{amsmath}
\usepackage{amssymb}

\usepackage{algorithm}
\usepackage{algpseudocode}
\AtBeginEnvironment{algorithmic}{%
  \footnotesize
  \setlength{\itemsep}{5pt}
  \setlength{\parsep}{5pt}
  \setlength{\topsep}{5pt}
}
\usepackage{float} 
\usepackage{booktabs}
\usepackage{multicol}

 \usepackage{bm}
 \usepackage{xcolor}
 \usepackage{soul}
 \usepackage{capt-of}
 \usepackage{array,tabularx}
\usepackage{etoolbox}
\usepackage{subcaption}
\usepackage{graphicx}

\usepackage{cite}

\makeatletter
\let\NAT@parse\undefined
\makeatother

\usepackage[]{hyperref}

\usepackage{cleveref}
\Crefname{definition}{Definition}{Definitions}
\Crefname{proposition}{Proposition}{Propositions}
\Crefname{theorem}{Theorem}{Theorems}
\Crefname{figure}{Fig.}{Figs.}
\Crefname{equation}{Eq.}{Eqs.}
\Crefname{section}{Section}{Sections}
\Crefname{subsection}{Section}{Sections}
\Crefname{subsubsection}{Section}{Sections}
\Crefname{appendix}{Appendix}{Appendices}
\Crefname{algorithm}{Algorithm}{Algorithms}
\Crefname{table}{Table}{Tables}

\newtheorem{lemma}{Lemma}[section]

\newtoggle{showacknowledgements}
\toggletrue{showacknowledgements} 

\newtoggle{showauthors}
\toggletrue{showauthors} 

\begin{document}

\bstctlcite{IEEEexample:BSTcontrol}

\title{Contracted Derivatives for Multibody Dynamics: Analysis and Optimization}

\iftoggle{showauthors}{%
\author{
    Horea-Alexandru C\u{a}r\u{a}mizaru$^{1,2,*}$,
    Shuli Wang$^{1,*}$,
    Carlos Mastalli$^{2}$,
    Michael Mistry$^{1}$ \\
    University of Edinburgh$^1$ Heriot-Watt University$^2$ \\
    Horea.Caramizaru@ed.ac.uk S.Wang-296@sms.ed.ac.uk C.Mastalli@hw.ac.uk Michael.Mistry@ed.ac.uk
    \thanks{$^{*}$These authors contributed equally to this work.}
}
}{%
    \author{\mbox{}}
}

\maketitle

\begin{abstract}

We develop analytical algorithms for contracted first- and second-order multibody inverse- and forward-dynamics derivatives. We embed contractions in rigid-body derivative recursions, using spatial-algebra identities to avoid costly intermediates. We derive a reverse-mode algorithm for contracted first-order inverse dynamics, extend it to second order, and obtain two complementary formulations for contracted second-order forward dynamics. We compare with automatic differentiation (AD) via computational-graph instruction counts on multibody systems of increasing size. Analytical methods consistently require fewer instructions. Graph optimization narrows the gap with most AD methods by removing redundancy, but analytical methods retain an advantage, especially at second order, by avoiding intermediate derivative objects that graph optimization cannot eliminate. These results distinguish complementary levels of derivative optimization---differentiation strategy, analytical reformulation, and computational-graph optimization---and highlight the importance of analytical derivatives and their ability to exploit multibody structure beyond general-purpose AD and graph optimization.
\end{abstract}

\noindent\textbf{\textit{Index Terms}}---%
Dynamics, optimization and optimal control, contracted derivatives, automatic differentiation, analytical derivatives.

\section{Introduction}
\label{sec:introduction}

Sensitivity analysis is a fundamental component in gradient-based optimization in robotics, supporting applications such as optimal control~\cite{mastalli2020crocoddyl,BOCK19841603}, state estimation, system identification~\cite{martinez2026identificationconstraintsdisturbancebayesian,10924714}, and co-design~\cite{dinev2022differentiableoptimalcontroldifferential}.
In these applications, derivatives of the robot dynamics are often evaluated repeatedly as part of an optimizer (e.g.,~\cite{frison2020_hpipm,rojas2026odynallshiftednoninteriorpointmethod}). For rigid body systems~\cite{carpentier_pinocchio_2019,felis2017rbdl}, efficient algorithms such as the recursive Newton--Euler algorithm (RNEA), for inverse dynamics (ID), and the articulated-body algorithm (ABA) for forward dynamics (FD), are computed in linear time by exploiting the recursive structure of the multibody kinematic tree~\cite{featherstoneRigidBodyDynamics2008}. Likewise, algorithms for rigid-body derivatives should exploit these structural and computational advantages.

Two common approaches are used to compute such sensitivities. \emph{Analytical differentiation}~\cite{carpentierAnalyticalDerivativesRigid2018, singhAnalyticalSecondOrderDerivatives2023a} explicitly differentiates the rigid-body recursions, exploiting spatial-algebra identities, sparsity, and problem-specific reuse~\cite{garofaloClosedFormComputation2013,singhEfficientAnalyticalDerivatives2022}. In contrast, \emph{automatic differentiation} (AD)~\cite{griewank2008evaluating} systematically applies the generalized chain rule to the computational graph~\cite{anderssonCasADiSoftwareFramework2019,cppad}. While analytical formulations provide direct control over the derivative computation, AD offers generality and automation for forward- and reverse-mode propagation, sparsity exploitation, and graph optimization~\cite{callejoPerformanceAutomaticDifferentiation2014,giftthalerAutomaticDifferentiationRigid2017,astudilloMixedUseAnalytical2021}.

An important computational aspect is the \emph{form in which the derivative is consumed}. Many downstream algorithms do not need a complete Jacobian. Forward mode naturally computes Jacobian--vector product (\texttt{JVP}):~$\mathbf{J}_{\boldsymbol{f}}(\mathbf{x})\boldsymbol{v}$, while reverse mode computes vector--Jacobian product (\texttt{VJP}):~$\boldsymbol{\mu}^{\top}\mathbf{J}_{\boldsymbol{f}}(\mathbf{x})$.

In both modes, contracting these tangent $\boldsymbol{v}$ or co-tangent $\boldsymbol{\mu}$ directions can avoid constructing unnecessary or redundant derivative information.

This observation becomes particularly important for second-order derivatives. For a \textit{vector-valued} dynamics map $f: \mathbb{R}^{n}\rightarrow\mathbb{R}^{m}$, the complete second-order derivative contains one Hessian for every output and can therefore be represented as a third-order tensor. When $m$ scales with $n$, explicitly constructing it requires $\mathcal{O}(n^3)$ scalar quantities. However, many robotics algorithms only require a \textit{contraction} of this tensor. For example, differential dynamic programming (DDP)~\cite{jacobsonNewSecondorderFirstorder1968} uses second-order dynamics terms after contraction with the value-function gradient~\cite{ngangaAcceleratingSecondOrderDifferential2021}, i.e.,
\begin{equation}
    \sum_{i=1}^{m}\mu_i\nabla^{2}f_i(\mathbf{x})
    =
    \boldsymbol{\mu}^{\top}\nabla^{2}\boldsymbol{f}(\mathbf{x})
    \label{eq:contracted_hessian}.
\end{equation}
The resulting object is a matrix rather than a third-order tensor, reducing the second-order information from $\mathcal{O}(n^3)$ to $\mathcal{O}(n^2)$.
The contraction in~\Cref{eq:contracted_hessian} should therefore be incorporated directly into the differentiation procedure rather than applied after constructing the complete derivative. The reverse-mode AD propagation provides a natural mechanism for doing so by accumulating contributions associated with different outputs before their individual Hessians are materialized~\cite{ngangaAcceleratingSecondOrderDifferential2021,ngangaAcceleratingHybridSystems2023a}.

The same principle can also be embedded directly into an \textit{analytical rigid-body recursion derivative}, combining contraction with spatial-algebra identities and problem-specific computational reuse.
%
%
This provides a natural basis for comparison between analytical and AD-based contracted multibody derivatives, as both approaches compute only the sensitivity information required by downstream algorithms.

Building on these observations, this work makes the following contributions:
\begin{itemize} \item We develop an analytical reverse-mode algorithm, denoted \texttt{d\_cID}, for computing the contracted first-order inverse-dynamics derivatives
$\nabla\left( \boldsymbol{\mu}^\top \boldsymbol{\mathrm{ID}} \right)$.

\item We extend this formulation to contracted second-order inverse-dynamics derivatives, denoted \texttt{dd\_cID},
$\nabla^2\left( \boldsymbol{\mu}^\top \boldsymbol{\mathrm{ID}} \right)$,
exploiting spatial-algebra identities to avoid the explicit construction of costly intermediate derivative operators.

\item We derive two efficient analytical formulations for the contracted second-order forward-dynamics derivatives
$\nabla^2\left( \boldsymbol{\eta}^\top \boldsymbol{\mathrm{FD}} \right)$,
denoted
\texttt{dd\_cFD}, and \texttt{Nganga\_dd\_cFD} (an improvement of Nganga and Wensing~\cite{ngangaAcceleratingSecondOrderDifferential2021}), from \texttt{dd\_cID} and first-order forward-dynamics derivatives.

\item We analyze the performance gains achieved through computational graph-level optimization and dedicated analytical formulations for contracted ID and FD derivatives.
\end{itemize}

Below, we begin by introducing existing work on contracted rigid-body dynamics algorithms.

\section{Related Work}
\label{sec:background}

Recent work on \emph{contracted} multibody dynamics derivatives has predominantly relied on AD. In particular, Nganga and Wensing~\cite{ngangaAcceleratingSecondOrderDifferential2021,ngangaAcceleratingHybridSystems2023a} showed that the second-order dynamics contractions can be evaluated directly using reverse-mode differentiation, avoiding the explicit construction of the complete third-order derivative tensor. This formulation is particularly well suited to model-based optimization methods~\cite{wensing2022optimizationbasedcontroldynamiclegged}, which often require these contractions rather than the complete tensor. Such contracted quantities also arise more broadly in the computation of the exact Hessians for nonlinear programming~\cite{sathyaEfficientEfficientAlgorithmsWholeBody2025} and second-order sensitivities in differential optimal control~\cite{dinevDifferentiableOptimalControl2022a}.

Complementary to these AD-based approaches for contracted derivatives, Singh, Russell, and Wensing developed dedicated analytical algorithms for full first- and second-order inverse and forward dynamics derivatives~\cite{singhEfficientAnalyticalDerivatives2022,singhAnalyticalSecondOrderPartial2022,singhSecondOrderDerivativesRigidBody2024}. By exploiting the recursive structure of multibody dynamics, spatial-algebra identities, structural sparsity, and reusable intermediate quantities, these methods demonstrated substantial computational advantages over generic differentiation procedures. These results motivate extending similar analytical techniques directly to contracted derivatives, for which dedicated formulations remain comparatively less explored. We next review the foundations of contracted rigid-body dynamics derivatives that underpin our developments.

\subsection{Second-order contracted inverse-dynamics derivatives}
Second-order contracted inverse-dynamics derivatives can be obtained by carrying the contraction through the differentiation:
\begin{equation}
    \boldsymbol{\mu}^\top
    \left[
    \frac{\partial^2 \boldsymbol{\mathrm{ID}}}
         {\partial \mathbf{z}_1\partial \mathbf{z}_2}
    \right]
    =
    \frac{\partial}{\partial \mathbf{z}_1}
    \left[
    \boldsymbol{\mathrm{\mu}}^\top
    \frac{\partial \boldsymbol{\mathrm{ID}}}{\partial \boldsymbol{\mathrm{z_2}}}
    \right]
    =
    \frac{\partial^2}{\partial \mathbf{z}_1\partial \mathbf{z}_2}
    \left[
    \boldsymbol{\mathrm{\mu}}^\top \boldsymbol{\mathrm{\tau}}
    \right],
\end{equation}
where $\mathbf{z}_1,\mathbf{z}_2 \in \{\boldsymbol{\mathrm{q}},\boldsymbol{\dot \mathrm{q}},\boldsymbol{\ddot \mathrm{q}}\}$.
Nganga and Wensing~\cite{ngangaAcceleratingSecondOrderDifferential2021} exploited this identity through a modified RNEA, which we denote by \texttt{mRNEA} (see~\Cref{alg:modified_rnea}), that evaluates the scalar contraction $s=\boldsymbol{\mathrm{\mu}}^\top\boldsymbol{\mathrm{\tau}}$ in a single forward recursion for a system with $\boldsymbol{N}$ degrees of freedom.

\begin{algorithm}[H]
\caption{\texttt{mRNEA} -- Modified RNEA}
\label{alg:modified_rnea}

\begin{algorithmic}[1]

\Require $\mathbf{q},\dot{\mathbf{q}},\ddot{\mathbf{q}},\bm{\mu},model$

\State $\mathbf{v}_0 = \mathbf{0},\;
       \mathbf{a}_0 = -\mathbf{a}_g,\;
       \mathbf{w}_0 = \mathbf{0},\;
       s = 0$

\For{$i = 1$ \textbf{to} $N$}

    \State $\mathbf{v}_i
    =
    {}^{i}\mathbf{X}_{p(i)}\mathbf{v}_{p(i)}
    +
    \mathbf{S}_i\mathbf{\dot{q}}_i$

    \State $\mathbf{w}_i
    =
    {}^{i}\mathbf{X}_{p(i)}\mathbf{w}_{p(i)}
    +
    \mathbf{S}_i\boldsymbol{\mu}_i$

    \State $\mathbf{a}_i
    =
    {}^{i}\mathbf{X}_{p(i)}\mathbf{a}_{p(i)}
    +
    (\mathbf{v}_i \times)\mathbf{S}_i\mathbf{\dot{q}}_i
    +
    \mathbf{S}_i\mathbf{\ddot{q}}_i$

    \State $s \mathrel{+}=
    \mathbf{w}_i^\top
    \left(
        \mathbf{I}_i\mathbf{a}_i
        +
        (\mathbf{v}_i \times^{*})
        \mathbf{I}_i\mathbf{v}_i
    \right)$

\EndFor

\State \Return $s \triangleq \bm{\mu}^\top\bm{\tau}$

\end{algorithmic}
\end{algorithm}


The desired second-order contracted derivatives can therefore be recovered directly as the Hessian of $s$. Nganga and Wensing evaluated this contracted Hessian by applying AD to \texttt{mRNEA}~\cite{ngangaAcceleratingSecondOrderDifferential2021}. Since differentiation is performed on a contraction, which is scalar-valued rather than on the full vector-valued RNEA output, the resulting computational graph is substantially smaller.

\subsection{Second-order contracted forward-dynamics derivatives}
\label{sec:nganga_dd_cFD_via_dd_cID}

Second-order contracted forward-dynamics derivatives can likewise be computed by applying reverse-mode AD to the articulated-body algorithm (ABA). Differentiating ABA twice, however, results in a comparatively large computational graph. To avoid this cost, Nganga and Wensing~\cite{ngangaAcceleratingSecondOrderDifferential2021} derived analytical relationships that recover $\nabla^{2}(\boldsymbol{\eta}^{\top} \textbf{FD})$ from $\nabla^{2}(\boldsymbol{\mu}^{\top} \textbf{ID})$ ones, following a similar compositional approach to the analytical first-order forward-dynamics derivatives of Carpentier and Mansard~\cite{carpentierAnalyticalDerivativesRigid2018}. To state these relationships, we define the mass-matrix-weighted contraction vector as
\begin{equation}
    \boldsymbol{\mu} \triangleq \mathbf{M}^{-1}\boldsymbol{\eta}
    = \boldsymbol{\mathrm{FD}}(\boldsymbol{q},\boldsymbol{\dot{q}}=\mathbf{0},\boldsymbol{\tau}=\boldsymbol{\eta},\boldsymbol{g}=\mathbf{0}),
\end{equation}
where $\boldsymbol{\mathbf{M}}\in\mathbb{R}^{n_v\times n_v}$ is the mass matrix and $\boldsymbol{\eta}\in\mathbb{R}^{n_v}$ is an arbitrary contraction vector. Furthermore, we denote the first-order forward-dynamics derivatives by
\begin{equation}
    \label{eq:N_Psi_Xi}
    \boldsymbol{\mathbf{N}}
    \triangleq
    \frac{\partial \boldsymbol{\mathrm{FD}}}{\partial \boldsymbol{\mathrm{q}}},
    \qquad
    \boldsymbol{\Psi}
    \triangleq
    \frac{\partial \boldsymbol{\mathrm{FD}}}{\partial \boldsymbol{\mathrm{\dot q}}},
    \qquad
    \boldsymbol{\Xi}
    \triangleq
    \frac{\partial \boldsymbol{\mathrm{FD}}}{\partial \boldsymbol{\mathrm{\tau}}}.
\end{equation}
Using these quantities, the contracted forward-dynamics Hessian blocks can be recovered from the contracted inverse-dynamics derivatives and first-order forward-dynamics derivatives. In particular, we denote
\begin{equation}
\label{eq:2.4}
\boldsymbol{\mathrm{A}}
:=
-\frac{1}{2}
\frac{\partial}{\partial \boldsymbol{\mathrm{q}}}
\left[
\boldsymbol{\mu}^\top
\frac{\partial \boldsymbol{\mathrm{ID}}}{\partial \boldsymbol{\mathrm{q}}}
\right]
-
\boldsymbol{\mathrm{N}}^\top
\frac{\partial}{\partial \boldsymbol{q}}
\left[
\boldsymbol{\mathrm{M}}\boldsymbol{\mathrm{\mu}}
\right],
\end{equation}
leading to the configuration block as

\begin{align}
    \label{eq:dqq_FD}
    \frac{\partial}{\partial \boldsymbol{\mathrm{q}}} \left[ \boldsymbol{\eta}^\top \frac{\partial \boldsymbol{\mathrm{FD}}}{\partial \boldsymbol{\mathrm{q}}} \right] 
        &= \boldsymbol{\mathrm{A}} + \boldsymbol{\mathrm{A}}^\top,\\
    \label{eq:dqdqd_FD}
    \frac{\partial}{\partial \boldsymbol{\mathrm{\dot q}}} \left[ \boldsymbol{\eta}^\top \frac{\partial \boldsymbol{\mathrm{FD}}}{\partial \boldsymbol{\mathrm{\dot q}}} \right] 
        &= - \frac{\partial}{\partial \boldsymbol{\mathrm{\dot q}}} \left[ \boldsymbol{\mu}^\top \frac{\partial \boldsymbol{\mathrm{ID}}}{\partial \boldsymbol{\mathrm{\dot q}}} \right], \\
    \label{eq:2.7}
    \frac{\partial}{\partial \boldsymbol{\mathrm{q}}} \left[ \boldsymbol{\eta}^\top \frac{\partial \boldsymbol{\mathrm{FD}}}{\partial \boldsymbol{\mathrm{\dot q}}} \right] 
        &= - \boldsymbol{\mathrm{\Psi}}^\top \frac{\partial}{\partial \boldsymbol{\mathrm{q}}} \left[ \boldsymbol{\mathrm{M}}\boldsymbol{\mu} \right] - \frac{\partial}{\partial \boldsymbol{\mathrm{q}}} \left[ \boldsymbol{\mu}^\top \frac{\partial \boldsymbol{\mathrm{ID}}}{\partial \boldsymbol{\mathrm{\dot q}}} \right], \\
    \label{eq:2.8}
    \frac{\partial}{\partial \boldsymbol{\mathrm{q}}} \left[ \boldsymbol{\eta}^\top \frac{\partial \boldsymbol{\mathrm{FD}}}{\partial \boldsymbol{\mathrm{\tau}}} \right] 
        &= - \boldsymbol{\mathrm{\Xi}}^\top \frac{\partial}{\partial \boldsymbol{\mathrm{q}}} \left[ \boldsymbol{\mathrm{M}}\boldsymbol{\mu} \right].
\end{align}






For details of the derivation, see \textbf{Section} \textbf{\textit{C}} from~\cite{ngangaAcceleratingSecondOrderDifferential2021}. These identities are particularly well-suited to optimal-control applications~\cite{jacobsonNewSecondorderFirstorder1968}, where first-order forward-dynamics derivatives are typically computed alongside second-order contractions~\cite{ngangaAcceleratingSecondOrderDifferential2021,sathyaEfficientEfficientAlgorithmsWholeBody2025}. The quantities required to recover the contracted second-order forward-dynamics derivatives are therefore already available, or can be obtained with relatively little additional computation, once the contracted second-order inverse-dynamics and first-order forward-dynamics derivatives have been evaluated. This avoids the substantially larger computational graph associated with differentiating ABA twice by reusing simpler functions and therefore removing computational redundancy.

Despite these developments, two questions remain comparatively underexplored. First, contracted inverse-dynamics derivatives have largely been obtained by applying AD (\texttt{VJP}) to modified RNEA variants rather than through dedicated analytical contracted differentiation. Such analytical formulations may expose either unnecessary or redundant computations that are not recovered automatically by a general-purpose differentiation tool. Second, the performance of AD-based contracted derivatives depends strongly, among other things, on the resulting computational graph and the computational-graph-optimization tools that are available. The effects of graph transformations~\cite{casadiCSE38} / optimization, such as common-subexpression elimination (CSE)~\cite{casadiCSE36}, part of \textsc{CasADi}~\cite{anderssonCasADiSoftwareFramework2019}, have not been systematically analyzed here. 

Evaluating these factors is therefore necessary to distinguish improvements that can be attributed directly to an analytical derivative formulation only from analytical optimization techniques that are also achievable through computational-graph analysis and optimization tools available within AD implementations.

Below, we introduce our efficient analytical contracted derivative to address these unexplored aspects.

\section{Efficient Contracted Dynamics Derivatives}

\subsection{Analytical First-Order Contracted ID Derivatives}
\label{sec:d_cID}

\begingroup
\setlength{\abovedisplayskip}{3pt}
\setlength{\belowdisplayskip}{3pt}
\setlength{\abovedisplayshortskip}{2pt}
\setlength{\belowdisplayshortskip}{2pt}

Starting from the modified RNEA formulation in~\Cref{alg:modified_rnea},
we consider the scalar contraction
\begin{equation}
s(\boldsymbol{\mathrm{q}},\boldsymbol{\mathrm{\dot q}},
  \boldsymbol{\mathrm{\ddot q}},\boldsymbol{\mu})
=
\boldsymbol{\mu}^{\top}
\boldsymbol{\tau}(\boldsymbol{\mathrm{q}},\boldsymbol{\mathrm{\dot q}},
                   \boldsymbol{\mathrm{\ddot q}}).
\end{equation}
Our goal is to compute its derivatives
\begin{equation}
\boldsymbol{\bar q}_i
\triangleq \frac{\partial s}{\partial\boldsymbol{q}_i},
\qquad
\boldsymbol{\bar{\dot q}}_i
\triangleq \frac{\partial s}{\partial\boldsymbol{\dot q}_i},
\qquad
\boldsymbol{\bar{\ddot q}}_i
\triangleq \frac{\partial s}{\partial\boldsymbol{\ddot q}_i},
\end{equation}
analytically, without applying reverse-mode AD to \texttt{mRNEA}.

In forward mode, the \textit{input seed} $\dot{\mathbf{x}}$ is kept \textit{fixed} while its
induced sensitivity is propagated from inputs to outputs,
$\dot{\mathbf{y}}=\mathbf{J}\dot{\mathbf{x}}$; in reverse mode, the \textit{output
seed} $\bar{\mathbf{y}}$ is kept \textit{fixed} while the corresponding \textit{adjoint
sensitivities} are propagated from outputs to inputs,
$\bar{\mathbf{x}}=\mathbf{J}^{\top}\bar{\mathbf{y}}$~\cite{griewank2008evaluating}.

In \texttt{mRNEA}, the joint-space weights $\boldsymbol{\mu}$ induce the
spatial quantities $\boldsymbol{w}_i$ propagated along the kinematic tree,
allowing the contraction to be decomposed into body-wise contributions:
\begin{equation}
s=\sum_{i=1}^{N}s_i,
\qquad
s_i\triangleq
\boldsymbol{w}_i^\top
\left(
\boldsymbol{I}_i\boldsymbol{a}_i
+
(\boldsymbol{v}_i\times^*)\boldsymbol{I}_i\boldsymbol{v}_i
\right).
\end{equation}
Thus, $\boldsymbol{w}_i$ represents at body $i$ the contraction weights
induced by $\boldsymbol{\mu}$, while
\begin{equation}
\bar{s}_i
\triangleq
\frac{\partial s}{\partial s_i}
=1.
\end{equation}

\endgroup

Applying the chain rule in reverse through the kinematic tree $\boldsymbol{\mathrm{w}}_i$, $\boldsymbol{\mathrm{v}}_i$, and $\boldsymbol{\mathrm{a}}_i$ from each parent to its children yields the adjoint recursions.
Starting from the scalar output, reverse-mode differentiation propagates adjoint sensitivities through the kinematic tree from children to parents:
\vspace{-0.05cm}
\begin{align}
    \mathbf{\bar{w}}_i
    &\triangleq
    \frac{\partial s}{\partial \mathbf{w}_i}
    =
    \sum_{c\in c(i)}
    \left(
    \frac{\partial \mathbf{w}_c}{\partial \mathbf{w}_i}
    \right)^\top
    \mathbf{\bar{w}}_c
    +
    \left(
    \frac{\partial s_i}{\partial \mathbf{w}_i}
    \right)^\top
    \bar s_i,
    \\
    \mathbf{\bar{a}}_i
    &\triangleq
    \frac{\partial s}{\partial \mathbf{a}_i}
    =
    \sum_{c\in c(i)}
    \left(
    \frac{\partial \mathbf{a}_c}{\partial \mathbf{a}_i}
    \right)^\top
    \mathbf{\bar{a}}_c
    +
    \left(
    \frac{\partial s_i}{\partial \mathbf{a}_i}
    \right)^\top
    \bar s_i,\nonumber
    \\
    \mathbf{\bar{v}}_i
    &\triangleq
    \frac{\partial s}{\partial \mathbf{v}_i}
    =
    \sum_{c\in c(i)}
    \left(
    \frac{\partial \mathbf{v}_c}{\partial \mathbf{v}_i}
    \right)^\top
    \mathbf{\bar{v}}_c
    +
    \left(
    \frac{\partial s_i}{\partial \mathbf{v}_i}
    \right)^\top
    \bar s_i
    +
    \left(
    \frac{\partial \mathbf{a}_i}{\partial \mathbf{v}_i}
    \right)^\top
    \mathbf{\bar{a}}_i,\nonumber
    \label{eq:bar_vi}
    \end{align}
    where $c(i)$ denotes the set of children of body $i$. From the parent-to-child spatial propagation,
    \begin{equation}
    \frac{\partial \mathbf{w}_c}{\partial \mathbf{w}_i}
    =
    \frac{\partial \mathbf{a}_c}{\partial \mathbf{a}_i}
    =
    \frac{\partial \mathbf{v}_c}{\partial \mathbf{v}_i}
    =
    {}^{c}\mathbf{X}_i.
\end{equation}

\Cref{alg:dmrnea} summarizes the $\nabla\left( \boldsymbol{\mu}^\top \boldsymbol{\mathrm{ID}} \right)$ as
 \texttt{d\_cID}, which maps these sensitivities to $\mathbf{\bar{q}}_i$, $\mathbf{\bar{\dot{q}}}_i$, and $\mathbf{\bar{\ddot{q}}}_i$ and computes the contracted first-order ID derivatives in $\mathcal{O}(n)$ time for a system with $\boldsymbol{N}$ degrees of freedom (DoF).

\begin{algorithm}[]
\caption{\texttt{d\_cID} -- Reverse-Mode Derivatives of Modified RNEA}
\label{alg:dmrnea}

\footnotesize
\vspace{0.5em}

\begin{algorithmic}[1]

\Require $\mathbf{q},\mathbf{\dot q},\mathbf{\ddot q},\boldsymbol{\mu},\textrm{model}$

\State
$\mathbf{v}_0 = 0,\quad
\mathbf{a}_0 = -\mathbf{a}_g,\quad
\mathbf{w}_0 = 0$

\For{$i=1,\ldots,N$}

    \State
    $\mathbf{w}_i
    =
    {}^{i}\mathbf{X}_{p(i)} \mathbf{w}_{p(i)}
    +
    \mathbf{S}_i \boldsymbol{\mu}_i$

    \State
    $\mathbf{v}_i
    =
    {}^{i}\mathbf{X}_{p(i)} \mathbf{v}_{p(i)}
    +
    \mathbf{S}_i \mathbf{\dot q}_i$

    \State
    $\mathbf{a}_i
    =
    {}^{i}\mathbf{X}_{p(i)} \mathbf{a}_{p(i)}
    +
    \mathbf{S}_i \mathbf{\ddot q}_i
    +
    \mathbf{v}_i \times \mathbf{S}_i \mathbf{\dot q}_i$

    \State
    $\mathbf{f}_i
    =
    \mathbf{I}_i \mathbf{a}_i
    +
    \mathbf{v}_i\times^* \mathbf{I}_i \mathbf{v}_i$

    \State
    $\displaystyle
    \frac{\partial \mathbf{f}_i}{\partial \mathbf{v}_i}
    =
    (\cdot)\times^* \mathbf{I}_i \mathbf{v}_i
    +
    \mathbf{v}_i\times^* \mathbf{I}_i$

    \State
    $\displaystyle
    \frac{\partial \mathbf{a}_i}{\partial \mathbf{v}_i}
    =
    (\cdot)\times \mathbf{S}_i\mathbf{\dot q}_i$

    \State
    $\mathbf{\bar v}_i=\mathbf{\bar a}_i=\mathbf{\bar w}_i=0$

\EndFor

\For{$i=N,\ldots,1$}

    \State
    $\mathbf{\bar w}_i \mathrel{+}= \mathbf{f}_i$

    \State
    $\mathbf{\bar f}_i = \mathbf{w}_i$

    \State
    $\mathbf{\bar a}_i
    \mathrel{+}=
    \mathbf{I}_i^\top \mathbf{\bar f}_i$

    \State
    $\displaystyle
    \mathbf{\bar v}_i
    \mathrel{+}=
    \left(
    \frac{\partial \mathbf{f}_i}{\partial \mathbf{v}_i}
    \right)^\top
    \mathbf{\bar f}_i
    +
    \left(
    \frac{\partial \mathbf{a}_i}{\partial \mathbf{v}_i}
    \right)^\top
    \mathbf{\bar a}_i$

    \If{$p(i)\neq0$}

        \State
        $\mathbf{\bar w}_{p(i)}
        \mathrel{+}=
        \left({}^{i}\mathbf{X}_{p(i)}\right)^\top
        \mathbf{\bar w}_i$

        \State
        $\mathbf{\bar a}_{p(i)}
        \mathrel{+}=
        \left({}^{i}\mathbf{X}_{p(i)}\right)^\top
        \mathbf{\bar a}_i$

        \State
        $\mathbf{\bar v}_{p(i)}
        \mathrel{+}=
        \left({}^{i}\mathbf{X}_{p(i)}\right)^\top
        \mathbf{\bar v}_i$

    \EndIf

    \State
    $\displaystyle
    \mathbf{\bar q}_i
    =
    \left(
    \frac{\partial \mathbf{w}_i}{\partial \mathbf{q}_i}
    \right)^\top
    \mathbf{\bar w}_i
    +
    \left(
    \frac{\partial \mathbf{v}_i}{\partial \mathbf{q}_i}
    \right)^\top
    \mathbf{\bar v}_i
    +
    \left(
    \frac{\partial \mathbf{a}_i}{\partial \mathbf{q}_i}
    \right)^\top
    \mathbf{\bar a}_i$

    \State
    $\displaystyle
    \mathbf{\bar{\dot q}}_i
    =
    \left(
    \frac{\partial \mathbf{v}_i}{\partial \mathbf{\dot q}_i}
    \right)^\top
    \mathbf{\bar v}_i
    +
    \left(
    \frac{\partial \mathbf{a}_i}{\partial \mathbf{\dot q}_i}
    \right)^\top
    \mathbf{\bar a}_i$

    \State
    $\displaystyle
    \mathbf{\bar{\ddot q}}_i
    =
    \left(
    \frac{\partial \mathbf{a}_i}{\partial \mathbf{\ddot q}_i}
    \right)^\top
    \mathbf{\bar a}_i$

\EndFor

\State
\Return $\mathbf{\bar q},\mathbf{\bar{\dot q}},\mathbf{\bar{\ddot q}}$

\end{algorithmic}
\end{algorithm}


\subsection{Contracted Second-Order Inverse Dynamics Derivatives}

For the following analytical formulations, we consider one-DoF joints with constant
body-frame motion subspaces $\mathbf{S}_i\in\mathbb{R}^{6}$ and scalar joint variables $\mathbf{q}_i,\mathbf{\dot q}_i,\mathbf{\ddot q}_i,\boldsymbol{\mu}_i\in\mathbb{R}$. 

The analytical reverse-mode formulation developed above can be extended to second order by differentiating the~\texttt{d\_cID} again in forward mode. The resulting algorithm (i.e.,~\texttt{dd\_cID}) directly computes the contracted second-order inverse-dynamics derivatives. 
\begin{equation}
    \frac{\partial^2 s}{\partial \mathbf{x}\,\partial \mathbf{y}},
    \qquad
    \mathbf{x},\mathbf{y}\in\{\mathbf{q}, \mathbf{\dot{ q}}, \mathbf{\ddot{q}}\},
\end{equation}
with $\mathcal{O}(n^2)$ complexity in the number of degrees of freedom.

Differentiation of the \texttt{d\_cID} introduces intermediate derivative operators that are costly to form. We avoid constructing them by exploiting spatial-algebra identities.

For \texttt{d\_cID}~(\Cref{alg:dmrnea}), the spatial-velocity adjoint is
\begin{equation}
\label{eq:v_i_bar}
\mathbf{\bar{v}}_i
=
\frac{\partial s}{\partial \mathbf{v}_i}
=
\mathbf{D}_{1i}^{\top}\mathbf{\bar{f}}_i
+
\mathbf{D}_{2i}^{\top}\mathbf{\bar{a}}_i
+
\sum_{c\in c(i)}
\left(\frac{\partial \mathbf{v}_c}{\partial \mathbf{v}_i}\right)^{\top}
\mathbf{\bar{v}}_c,
\end{equation}
\vspace{-1em}
\begin{align}
\mathbf{D}_{1i}
\triangleq&
\frac{\partial \mathbf{f}_i}{\partial \mathbf{v}_i}
=
(\cdot)\times^{*}\mathbf{I}_i\mathbf{v}_i
+
\mathbf{v}_i\times^{*}\mathbf{I}_i, \label{eq:D_1i}\\
\mathbf{D}_{2i}
\triangleq&
\dfrac{\partial \mathbf{a}_i}{\partial \mathbf{v}_i}
= (\cdot)\times \mathbf{S}_i\mathbf{\dot q}_i, \label{eq:D_2i}
\end{align}
\textit{where $\mathbf{f}_i=\mathbf{I}_i\mathbf{a}_i+
\mathbf{v}_i\times^{*}\mathbf{I}_i\mathbf{v}_i$, 
and where $(\cdot)\times \mathbf{v}$ operator satisfies $[(\cdot)\times \mathbf{v}]\,\mathbf{w} = \mathbf{w}\times \mathbf{v}$}.

Differentiating $\mathbf{\bar{v}}_i$ again introduces derivatives of
$\mathbf{D}_{1i}$ as $\partial \mathbf{\bar{v}}_i/\partial \mathbf{u}$ with respect to $\mathbf{u} \in \{\mathbf{q}, \mathbf{\dot q}\}$,
\begin{equation}
\label{eq:D_i_dq}
\left(
\frac{\partial\mathbf{D}_{1i}}{\partial\mathbf{u}}
\right)^{\top}\mathbf{\bar{f}}_i .
\end{equation}
Let
$\mathbf{C}_i\triangleq
\partial\mathbf{v}_i/\partial\mathbf{u}
\in\mathbb{R}^{6\times n}$ then
\begin{equation}
\label{eq:3rd_order_tensor}
\left(
\frac{\partial\mathbf{D}_{1i}}{\partial\mathbf{u}}
\right)^{\top}
=
\left[
(\cdot)\times^{*}\mathbf{I}_i\mathbf{C}_i
+
\mathbf{C}_i\times^{*}\mathbf{I}_i
\right]^{\top},
\end{equation}
requiring the construction of a third-order $6\times6\times N$ tensor for each $\mathbf{u}$, where $N$ is the DoF.
%
Instead, we contract \Cref{eq:3rd_order_tensor} with $\mathbf{\bar{f}}_i$ computing directly a $6\times N$ matrix by using:
\begin{equation}
\label{eq:cross_product_identity}
[(\cdot)\times^{*}\mathbf{A}]^{\top}\mathbf{w}
=
-\mathbf{w}\times^{*}\mathbf{A},
\qquad
[\mathbf{w}\times^{*}]^{\top}
=
-[\mathbf{w}\times],
\end{equation}
where the first identity is proven in
\Cref{lem:cross_product_identity}, we obtain
\begin{align}
\left(
\frac{\partial\mathbf{D}_{1i}}{\partial\mathbf{u}}
\right)^{\top}\mathbf{\bar{f}}_i
&=
\left[
(\cdot)\times^{*}\mathbf{I}_i\mathbf{C}_i
+
\mathbf{C}_i\times^{*}\mathbf{I}_i
\right]^{\top}\mathbf{\bar{f}}_i
\nonumber\\
&=
-\mathbf{\bar{f}}_i\times^{*}\mathbf{I}_i\mathbf{C}_i
+
\mathbf{I}_i^{\top}
(\mathbf{\bar{f}}_i\times\mathbf{C}_i)
\nonumber\\
&=
\left(
-\mathbf{\bar{f}}_i\times^{*}\mathbf{I}_i
+
\mathbf{I}_i^{\top}[\mathbf{\bar{f}}_i\times]
\right)\mathbf{C}_i
\nonumber\\
&=
-\left(\mathbf{A}+\mathbf{A}^{\top}\right)\mathbf{C}_i,
\label{eq:Dq_contracted}
\end{align}
with
\begin{equation}
\label{eq:A_simplification}
\mathbf{A}
\triangleq
\mathbf{\bar{f}}_i\times^{*}\mathbf{I}_i,
\qquad
\mathbf{A}^{\top}
=-
\mathbf{I}_i^{\top}[\mathbf{\bar{f}}_i\times].
\end{equation}

Thus, the contraction is evaluated by applying a single spatial operator to $\mathbf{C}_i$, after computing only half of the expression inside the parentheses, avoiding the explicit construction of $\partial \mathbf{D}_{1i}/\partial \mathbf{q}$ for each derivative direction. The same principle is applied throughout \texttt{dd\_cID}, summarized in~\Cref{alg:ddmrnea}.

\begin{lemma}[Spatial Cross-Product Identity]
\label{lem:cross_product_identity}
For~any~spatial vector $\mathbf{w}\in\mathbb{R}^{6}$ and compatible matrix~$\mathbf{A}$,
\begin{equation}
\label{eq:cross_product_identity_proof}
\left[(\cdot)\times^{*}\mathbf{A}\right]^{\top}\mathbf{w}
=
-\mathbf{w}\times^{*}\mathbf{A}.
\end{equation}
\end{lemma}

\begin{proof}
\label{sec:proof_cross_product_identity}
Consider an arbitrary spatial vector $\mathbf{z}\in\mathbb{R}^{6}$. Left-multiplying by $\mathbf{z}^\top$ and using the scalar nature of the resulting expression gives
\begin{align}
    \mathbf{z}^{\top}
    \left[(\cdot)\times^{*}\mathbf{A}\right]^{\top}\mathbf{w}\nonumber
    &=
    \mathbf{w}^{\top}
    \left[(\cdot)\times^{*}\mathbf{A}\right]\mathbf{z}\nonumber
    \\
    &=
    \mathbf{w}^{\top}(\mathbf{z}\times^{*}\mathbf{A})\nonumber
    \\
    &=
    -\,\mathbf{w}^{\top}[\mathbf{z}\times]^{\top}\mathbf{A}\nonumber
    \\
    &=
    -\,\mathbf{A}^{\top}(\mathbf{z}\times \mathbf{w})\nonumber
    \\
    &=
    \mathbf{A}^{\top}(\mathbf{w}\times \mathbf{z})\nonumber
    \\
    &=
    \mathbf{z}^{\top}[\mathbf{w}\times]^{\top}\mathbf{A}\nonumber
    \\
    &=
    -\,\mathbf{z}^{\top}[\mathbf{w}\times^{*}]\mathbf{A}.
\end{align}
Since this equality holds for arbitrary $\mathbf{z}$, the identity in~\Cref{eq:cross_product_identity_proof} follows.
\end{proof}


\begin{algorithm}[H]
\caption{\texttt{dd\_cID} -- \textit{Forward-over-Reverse} Derivatives of Modified RNEA}
\label{alg:ddmrnea}
\begin{algorithmic}[1]

\Require $\mathbf{q},\mathbf{\dot{q}},\mathbf{\ddot{q}},\boldsymbol{\mu},\mathrm{model}$

\State \textbf{Differentiation of the First Derivative Forward Pass} (Algorithm~\ref{alg:ddmrnea_forward})

\State \textbf{Differentiation of the First Derivative Backward Pass} (Algorithm~\ref{alg:ddmrnea_backward})
\State \textbf{Symmetry Reconstruction}

\State \Return
$\displaystyle
\frac{\partial \mathbf{\bar{q}}}{\partial \mathbf{q}},
\;
\frac{\partial \mathbf{\bar{q}}}{\partial \mathbf{\dot q}},
\;
\frac{\partial \mathbf{\bar{\dot q}}}{\partial \mathbf{\dot q}},
\;
\frac{\partial \mathbf{\bar{q}}}{\partial \mathbf{\ddot q}}
\;
\left(
\text{i.e., }
\mathbf{H_{qq}},
\;
\mathbf{H_{\dot{q}q}},
\;
\mathbf{H_{\dot{q}\dot{q}}},
\;
\mathbf{H_{\ddot{q}q}}
\right)
$

\end{algorithmic}
\end{algorithm}


\subsection{Contracted Second-Order Forward Dynamics via Inverse Dynamics}
\label{sec:dd_c_FD_via_inverse_dynamics}

The derivative of $\mathbf{M}\boldsymbol{\mu}$ appearing in~\Cref{eq:2.4,eq:2.8} can be expressed directly in terms of the contracted inverse-dynamics derivatives. Using the symmetry of the mass matrix, $\mathbf{M}=\mathbf{M}^\top$, we obtain
\[
\mathbf{M}\boldsymbol{\mu}
=
(\boldsymbol{\mu}^\top \mathbf{M})^\top
=
\left(
\frac{\partial (\boldsymbol{\mu}^\top \mathbf{ID})}
{\partial \mathbf{\ddot{q}}}
\right)^\top.
\]
Differentiating with respect to $\mathbf{q}$ then gives
\[
\frac{\partial (\mathbf{M}\boldsymbol{\mu)}}{\partial \mathbf{q}}
=
\left(
\frac{\partial (\boldsymbol{\mu}^\top \mathbf{ID})}
{\partial \mathbf{q} \partial \mathbf{\ddot{q}}}
\right)^\top
=
\frac{\partial^2 (\boldsymbol{\mu}^\top \mathbf{ID})}
{\partial \mathbf{\ddot{q}}\,\partial \mathbf{q}}.
\]
Therefore, starting from~\Cref{eq:N_Psi_Xi,eq:2.4,eq:dqq_FD,eq:dqdqd_FD,eq:2.7,eq:2.8}, the analytical expressions from \texttt{dd\_cID} to \texttt{dd\_cFD} can be reformulated as:
\[
\mathbf{H_{qq}}
\triangleq
\frac{\partial^2 (\boldsymbol{\mu}^\top \mathbf{ID})}
{\partial \mathbf{q}\,\partial \mathbf{q}},
\qquad
\mathbf{H_{\dot{q}q}}
\triangleq
\frac{\partial^2 (\boldsymbol{\mu}^\top \mathbf{ID})}
{\partial \mathbf{\dot{q}}\,\partial \mathbf{q}},
\]

\[
\mathbf{H_{\dot{q}\dot{q}}}
\triangleq
\frac{\partial^2 (\boldsymbol{\mu}^\top \mathbf{ID})}
{\partial \mathbf{\dot{q}}\,\partial \mathbf{\dot{q}}},
\qquad
\mathbf{H_{\ddot{q}q}}
\triangleq
\frac{\partial^2 (\boldsymbol{\mu}^\top \mathbf{ID})}
{\partial \mathbf{\ddot{q}}\,\partial \mathbf{q}}.
\]


\begin{equation}
\begin{aligned}
\mathbf{A}
&:= -\tfrac{1}{2}\mathbf{H}_\mathbf{qq}
    -\mathbf{N}^{\top}\mathbf{H}_\mathbf{\ddot q q},
\\[-0.1em]
\nabla^2_\mathbf{qq}(\boldsymbol{\eta}^{\top}\mathbf{FD})
&= \mathbf{A}+\mathbf{A}^{\top},
\\[-0.1em]
\nabla^2_\mathbf{\dot q\dot q}(\boldsymbol{\eta}^{\top}\mathbf{FD})
&= -\mathbf{H}_\mathbf{\dot q\dot q},
\\[-0.1em]
\nabla^2_\mathbf{q\dot q}(\boldsymbol{\eta}^{\top}\mathbf{FD})
&= -\boldsymbol{\Psi}^{\top}\mathbf{H}_\mathbf{\ddot q q}
   -\mathbf{H}_\mathbf{q\dot q},
\\[-0.1em]
\nabla^2_{\mathbf{q}\boldsymbol{\tau}}(\boldsymbol{\eta}^{\top}\mathbf{FD})
&= -\boldsymbol{\Xi}^{\top}\mathbf{H}_\mathbf{\ddot q q}.
\end{aligned}
\end{equation}


\begin{algorithm}[]
\caption{Differentiation of the First Derivative Forward Pass -- Second-Order Modified RNEA Derivatives}
\label{alg:ddmrnea_forward}
\footnotesize

\vspace{-0.5mm}
{\scriptsize\itshape
\noindent
\textit{Notation:} $\mathcal{I}_i(\mathbf{x})$,  denotes the insertion of \(\mathbf{x}\) into the \(i\)-th column of the target matrix.
\par}
\vspace{0.3mm}

\begin{algorithmic}[1]


\State $\mathbf{v}_0=\mathbf{0},\quad \mathbf{a}_0=-\mathbf{a}_g,\quad \mathbf{w}_0=\mathbf{0}$

\For{$i=1,\ldots,N$}

    \State $\mathbf{w}_i={}^i\mathbf{X}_{p(i)}\mathbf{w}_{p(i)}+\mathbf{S}_i\mu_i$

    \State $\mathbf{v}_i={}^i\mathbf{X}_{p(i)}\mathbf{v}_{p(i)}+\mathbf{S}_i \mathbf{\dot q}_i$

    \State $\mathbf{a}_i={}^i\mathbf{X}_{p(i)}\mathbf{a}_{p(i)}+\mathbf{S}_i\mathbf{\ddot q}_i+\mathbf{v}_i\times \mathbf{S}_i\mathbf{\dot q}_i$

    \State $\mathbf{f}_i=\mathbf{I}_i\mathbf{a}_i+\mathbf{v}_i\times^*\mathbf{I}_i\mathbf{v}_i$

    \State
    $\mathbf{D}_{1i}\triangleq
    \left.
    \dfrac{\partial \mathbf{f}_i}{\partial \mathbf{v}_i}
    \right|_{\mathbf{a}_i\,\mathrm{fixed}}
    =
    (\cdot)\times^*\mathbf{I}_i\mathbf{v}_i
    +
    \mathbf{v}_i\times^*\mathbf{I}_i$

    \State
    $\mathbf{D}_{2i}\triangleq
    \dfrac{\partial \mathbf{a}_i}{\partial \mathbf{v}_i}
    =
    (\cdot)\times \mathbf{S}_i\mathbf{\dot q}_i$

    \State
    $\dfrac{\partial {}^{i}\mathbf{X}_{p(i)}}{\partial \mathbf{q}_i}
    =
    \mathbf{-S}_i\times{}^{i}\mathbf{X}_{p(i)}$

    \State
    $\mathbf{C}\mathbf{v}_i
    \triangleq
    \dfrac{\partial \mathbf{v}_i}{\partial \mathbf{q_i}}
    =
    \dfrac{\partial {}^{i}\mathbf{X}_p}{\partial \mathbf{q}_i}\mathbf{v}_{p(i)}$

    \State
    $\mathbf{C}\mathbf{a}_i
    \triangleq
    \left.
    \dfrac{\partial \mathbf{a}_i}{\partial \mathbf{q}_i}
    \right|_{\mathbf{v}_i,\,\mathbf{a}_{p(i)}\,\mathrm{fixed}}
    =
    \dfrac{\partial {}^{i}\mathbf{X}_p}{\partial \mathbf{q}_i}\mathbf{a}_{p(i)}$

    \State
    $\mathbf{C}\mathbf{w}_i
    \triangleq
    \dfrac{\partial \mathbf{w}_i}{\partial \mathbf{q}_i}
    =
    \dfrac{\partial {}^{i}\mathbf{X}_p}{\partial \mathbf{q}_i}\mathbf{w}_{p(i)}$

    \State
    $\mathbf{Ea}_i
    \triangleq
    \dfrac{\partial \mathbf{a}_i}{\partial \mathbf{\dot q}_i}
    =
    \mathbf{v}_i\times \mathbf{S}_i$







    \State
    $\dfrac{\partial \mathbf{v}_i}{\partial \mathbf{q}}
    =
    \mathcal{I}_i(\mathbf{C}\mathbf{v}_i)
    +
    {}^{i}\mathbf{X}_{p(i)}
    \dfrac{\partial \mathbf{v}_{p(i)}}{\partial \mathbf{q}}$
    
    \State
    $\dfrac{\partial \mathbf{v}_i}{\partial \mathbf{\dot q}}
    =
    \mathcal{I}_i(\mathbf{S}_i)
    +
    {}^{i}\mathbf{X}_{p(i)}
    \dfrac{\partial \mathbf{v}_{p(i)}}{\partial \mathbf{\dot q}}$
    
    \State
    $\dfrac{\partial \mathbf{a}_i}{\partial \mathbf{q}}
    =
    \mathbf{D}_{2i}
    \dfrac{\partial \mathbf{v}_i}{\partial \mathbf{q}}
    +
    \mathcal{I}_i(\mathbf{C}\mathbf{a}_i)
    +
    {}^{i}\mathbf{X}_{p(i)}
    \dfrac{\partial \mathbf{a}_{p(i)}}{\partial \mathbf{q}}$
    
    \State
    $\dfrac{\partial \mathbf{a}_i}{\partial \mathbf{\dot q}}
    =
    \mathbf{D}_{2i}
    \dfrac{\partial \mathbf{v}_i}{\partial \mathbf{\dot q}}
    +
    \mathcal{I}_i(\mathbf{Ea}_i)
    +
    {}^{i}\mathbf{X}_{p(i)}
    \dfrac{\partial \mathbf{a}_{p(i)}}{\partial \mathbf{\dot q}}$
    
    \State
    $\dfrac{\partial \mathbf{a}_i}{\partial \mathbf{\ddot q}}
    =
    \mathcal{I}_i(\mathbf{S}_i)
    +
    {}^{i}\mathbf{X}_{p(i)}
    \dfrac{\partial \mathbf{a}_{p(i)}}{\partial \mathbf{\ddot q}}$
    
    \State
    $\dfrac{\partial \mathbf{w}_i}{\partial \mathbf{q}}
    =
    \mathcal{I}_i(\mathbf{C}\mathbf{w}_i)
    +
    {}^{i}\mathbf{X}_{p(i)}
    \dfrac{\partial \mathbf{w}_{p(i)}}{\partial \mathbf{q}}$

\EndFor

\end{algorithmic}
\end{algorithm}


Once \texttt{dd\_cID} and the first-order forward-dynamics derivatives have been evaluated, all quantities required to construct \texttt{dd\_cFD} are available. The contracted second-order forward-dynamics derivatives can therefore be assembled analytically with $\mathcal{O}(n^3)$ complexity.

Another way to build the $\nabla^2\left( \boldsymbol{\eta}^\top \boldsymbol{\mathrm{FD}} \right)$ is by following the solution introduced by Nganga and Wensing~\cite{ngangaAcceleratingSecondOrderDifferential2021}, briefly explained in \ref{sec:nganga_dd_cFD_via_dd_cID}, using \texttt{dd\_cID}
as $\nabla^{2}(\boldsymbol{\mu}^{\top}\mathbf{ID})$ instead. The resulting method, \texttt{Nganga\_dd\_cFD}, retains the original algorithm's complexity, $\mathcal{O}(n^2)$, while benefiting from an improved version of $\nabla^{2}(\boldsymbol{\mu}^{\top}\mathbf{ID})$. 

\begin{algorithm}[!tbp]
\caption{Differentiation of the First Derivative Backward Pass -- Second-Order Modified RNEA Derivatives}
\label{alg:ddmrnea_backward}




\vspace{-0.5mm}
{\scriptsize\itshape
\noindent
\textit{Notation:} $u_{[i:]}$, with $u\in\{q,\dot q,\ddot q\}$
entries associated with body $i$ and its subtree. \\
\textit{Notation:} $\mathcal{I}_i(\mathbf{x})$,  denotes the insertion of \(\mathbf{x}\) into the \(i\)-th column of the target matrix.
\par}
\vspace{0.3mm}

\begin{algorithmic}[1]
\For{$i=1,\ldots,N$}
    \State
    $\mathbf{\bar v}_i=\mathbf{\bar a}_i=\mathbf{\bar w}_i=\mathbf{0}$
    
    \State
    $\dfrac{\partial \mathbf{\bar w}_i}{\partial \mathbf{q}}
    =
    \dfrac{\partial \mathbf{\bar v}_i}{\partial \mathbf{q}}
    =
    \dfrac{\partial \mathbf{\bar a}_i}{\partial \mathbf{q}}
    =
    \dfrac{\partial \mathbf{\bar v}_i}{\partial \mathbf{\dot q}}
    =
    \dfrac{\partial \mathbf{\bar w}_i}{\partial \mathbf{\dot q}}
    =
    \dfrac{\partial \mathbf{\bar w}_i}{\partial \mathbf{\ddot q}}
    =\mathbf{0}$
\EndFor
\For{$i=N,\ldots,1$}

    \State
    $\mathbf{\bar f}_i=\mathbf{w}_i$\;\;\;\;
    $\mathbf{\bar w}_i
    \mathrel{+}=\mathbf{f}_i$\;\;\;\;
    $\mathbf{\bar a}_i
    \mathrel{+}=\mathbf{I}_i^\top \mathbf{w}_i$\;\;\;\;
    $\mathbf{\bar v}_i
    \mathrel{+}=
    \mathbf{D}_{1i}^\top \mathbf{\bar f}_i
    +
    \mathbf{D}_{2i}^\top\mathbf{\bar a}_i$

    \State
    $\dfrac{\partial \mathbf{f}_i}{\partial \mathbf{q}}
    =
    \mathbf{I}_i\dfrac{\partial \mathbf{a}_i}{\partial \mathbf{q}}
    +
    \mathbf{D}_{1i}\dfrac{\partial \mathbf{v}_i}{\partial \mathbf{q}}$

    \State
    $\dfrac{\partial \mathbf{f}_i}{\partial\mathbf{\dot q}}
    =
    \mathbf{I}_i\dfrac{\partial \mathbf{a}_i}{\partial\mathbf{\dot q}}
    +
    \mathbf{D}_{1i}\dfrac{\partial \mathbf{v}_i}{\partial\mathbf{\dot q}}$

    \State
    $\dfrac{\partial \mathbf{f}_i}{\partial\mathbf{\ddot q}}
    =
    \mathbf{I}_i\dfrac{\partial \mathbf{a}_i}{\partial\mathbf{\ddot q}}$\;\;\;
    $\dfrac{\partial \mathbf{\bar w}_i}{\partial \mathbf{q}}
    \mathrel{+}=
    \dfrac{\partial \mathbf{f}_i}{\partial \mathbf{q}}$\;\;\;
    $\dfrac{\partial \mathbf{\bar w}_i}{\partial\mathbf{\dot q}}
    \mathrel{+}=
    \dfrac{\partial \mathbf{f}_i}{\partial\mathbf{\dot q}}$\;\;\;
    $\dfrac{\partial \mathbf{\bar w}_i}{\partial\mathbf{\ddot q}}
    \mathrel{+}=
    \dfrac{\partial \mathbf{f}_i}{\partial\mathbf{\ddot q}}$

    \State
    $\dfrac{\partial \mathbf{D}_{2i}}{\partial\mathbf{\dot q}_i}
    =
    (\cdot)\times \mathbf{S}_i$

    \State
    $
    \mathbf{J}_i
    =
    \mathbf{I}_i^{\top}[\mathbf{\bar{f}}_i\times]
    $
    
    \State
    $
    \mathbf{K}_i
    =
    \mathbf{J}_i^{\top}
    +
    \mathbf{J}_i
    $

    \State
    $\dfrac{\partial \mathbf{\bar a}_i}{\partial \mathbf{q}}
    \mathrel{+}=
    \mathbf{I}_i^\top
    \dfrac{\partial \mathbf{w}_i}{\partial \mathbf{q}}$

    \State
    $\dfrac{\partial \mathbf{\bar v}_i}{\partial \mathbf{q}}
    \mathrel{+}=
    \mathbf{K}_i\dfrac{\partial \mathbf{v}_i}{\partial \mathbf{q}}
    +
    \mathbf{D}_{1i}^\top
    \dfrac{\partial \mathbf{w}_i}{\partial \mathbf{q}}
    +
    \mathbf{D}_{2i}^\top
    \dfrac{\partial \mathbf{\bar a}_i}{\partial \mathbf{q}}$    

    \State
    $\dfrac{\partial \mathbf{\bar v}_i}{\partial\mathbf{\dot q}}
    \mathrel{+}=
    \mathbf{K}_i\dfrac{\partial \mathbf{v}_i}{\partial \mathbf{\dot q}}
    +
    \mathcal{I}_i\left(\left(
    \dfrac{\partial \mathbf{D}_{2i}}{\partial\mathbf{\dot q}_i}
    \right)^\top\mathbf{\bar a}_i\right)$

    \If{$p(i)\neq0$}

        \State
        $\mathbf{\bar w}_{p(i)}
        \mathrel{+}=
        {}^i\mathbf{X}_{p(i)}^\top\mathbf{\bar w}_i$

        \State
        $\mathbf{\bar a}_{p(i)}
        \mathrel{+}=
        {}^i\mathbf{X}_{p(i)}^\top\mathbf{\bar a}_i$

        \State
        $\mathbf{\bar v}_{p(i)}
        \mathrel{+}=
        {}^i\mathbf{X}_{p(i)}^\top\mathbf{\bar v}_i$

        \State
        $\dfrac{\partial \mathbf{\bar w}_{p(i)}}{\partial \mathbf{q}}
        \mathrel{+}=
        \mathcal{I}_i\left(\left(\dfrac{\partial {}^i\mathbf{X}_{p(i)}}{\partial \mathbf{q}_i}\right)^{\top}\mathbf{\bar w}_i\right)
        +
        {}^i\mathbf{X}_{p(i)}^{\top}
        \dfrac{\partial \mathbf{\bar w}_i}{\partial \mathbf{q}}$

        \State
        $\dfrac{\partial \mathbf{\bar a}_{p(i)}}{\partial \mathbf{q}}
        \mathrel{+}=
        \mathcal{I}_i\left(\left(\dfrac{\partial {}^i\mathbf{X}_{p(i)}}{\partial \mathbf{q}_i}\right)^{\top}\mathbf{\bar a}_i\right)
        +
        {}^i\mathbf{X}_{p(i)}^{\top}
        \dfrac{\partial \mathbf{\bar a}_i}{\partial \mathbf{q}}$

        \State
        $\dfrac{\partial \mathbf{\bar v}_{p(i)}}{\partial \mathbf{q}}
        \mathrel{+}=
        \mathcal{I}_i\left(\left(\dfrac{\partial {}^i\mathbf{X}_{p(i)}}{\partial \mathbf{q}_i}\right)^{\top}\mathbf{\bar v}_i\right)
        +
        {}^i\mathbf{X}_{p(i)}^{\top}
        \dfrac{\partial \mathbf{\bar v}_i}{\partial \mathbf{q}}$

        \State
        $\dfrac{\partial \mathbf{\bar v}_{p(i)}}{\partial\mathbf{\dot q}}
        \mathrel{+}=
        {}^i\mathbf{X}_{p(i)}^{\top}
        \dfrac{\partial \mathbf{\bar v}_i}{\partial\mathbf{\dot q}}$

        \State
        $\dfrac{\partial \mathbf{\bar w}_{p(i)}}{\partial\mathbf{\dot q}}
        \mathrel{+}=
        {}^i\mathbf{X}_{p(i)}^{\top}
        \dfrac{\partial \mathbf{\bar w}_i}{\partial\mathbf{\dot q}}$

        \State
        $\dfrac{\partial \mathbf{\bar w}_{p(i)}}{\partial\mathbf{\ddot q}}
        \mathrel{+}=
        {}^i\mathbf{X}_{p(i)}^{\top}
        \dfrac{\partial \mathbf{\bar w}_i}{\partial\mathbf{\ddot q}}$

    \EndIf

    \State
    $\dfrac{\partial \mathbf{Ea}_i}{\partial \mathbf{q}_i}
    =\mathbf{Cv}_i\times \mathbf{S}_i$
    \;\;\;\;$\dfrac{\partial \mathbf{Cw}_i}{\partial \mathbf{q}_i}
    =-\mathbf{S}_i\times \mathbf{Cw}_i$

    \State
    $\dfrac{\partial \mathbf{Cv}_i}{\partial \mathbf{q}_i}
    =-\mathbf{S}_i\times \mathbf{Cv}_i$
    \;\;$\dfrac{\partial \mathbf{Ca}_i}{\partial \mathbf{q}_i}
    =-\mathbf{S}_i\times \mathbf{Ca}_i$

    \State
    $\begin{aligned}
    \dfrac{\partial \mathbf{\bar q}_i}{\partial \mathbf{q}_{[i:]}}
    =&\;
    \mathcal{I}_i\left(
    \left(
    \dfrac{\partial \mathbf{Cw}_i}{\partial \mathbf{q}_i}
    \right)^\top \mathbf{\bar w}_i
    \right)
    +
    \mathbf{Cw}_i^\top
    \dfrac{\partial \mathbf{\bar w}_i}{\partial \mathbf{q}_{[i:]}}
    \\
    &+
    \mathcal{I}_i\left(
    \left(
    \dfrac{\partial \mathbf{Cv}_i}{\partial \mathbf{q}_i}
    \right)^\top \mathbf{\bar v}_i
    \right)
    +
    \mathbf{Cv}_i^\top
    \dfrac{\partial \mathbf{\bar v}_i}{\partial \mathbf{q}_{[i:]}}
    \\
    &+
    \mathcal{I}_i\left(
    \left(
    \dfrac{\partial \mathbf{Ca}_i}{\partial \mathbf{q}_i}
    \right)^\top \mathbf{\bar a}_i
    \right)
    +
    \mathbf{Ca_i}^\top
    \dfrac{\partial \mathbf{\bar a}_i}{\partial \mathbf{q}_{[i:]}}
    \end{aligned}$

    \State
    $\dfrac{\partial \mathbf{\bar q}_i}{\partial\mathbf{\dot q}_{[i:]}}
    =
    \mathbf{Cw}_i^\top
    \dfrac{\partial \mathbf{\bar w}_i}{\partial\mathbf{\dot q}_{[i:]}}
    +
    \mathbf{Cv}_i^\top
    \dfrac{\partial \mathbf{\bar v}_i}{\partial\mathbf{\dot q}_{[i:]}}$

    \State
    $\dfrac{\partial \mathbf{\bar{\dot q}}_i}{\partial \mathbf{q}_{[i:]}}
    =
    \mathbf{S}_i^\top
    \dfrac{\partial \mathbf{\bar v}_i}{\partial \mathbf{q}_{[i:]}}
    +
    \mathcal{I}_i\left(
    \left(
    \dfrac{\partial \mathbf{Ea}_i}{\partial \mathbf{q}_i}
    \right)^\top\mathbf{\bar a}_i
    \right)
    +
    \mathbf{Ea}_i^\top
    \dfrac{\partial \mathbf{\bar a}_i}{\partial \mathbf{q}_{[i:]}}$

    \State
    $\dfrac{\partial \mathbf{\bar{\dot q}}_i}{\partial\mathbf{\dot q}_{[i:]}}
    =
    \mathbf{S}_i^\top
    \dfrac{\partial \mathbf{\bar v}_i}{\partial\mathbf{\dot q}_{[i:]}}$

    \State
    $\dfrac{\partial \mathbf{\bar{\ddot q}}_i}{\partial \mathbf{q}_{[i:]}}
    =
    \mathbf{S}_i^\top
    \dfrac{\partial \mathbf{\bar a}_i}{\partial \mathbf{q}_{[i:]}}$

    \State
    $\dfrac{\partial \mathbf{\bar q}_i}{\partial\mathbf{\ddot q}_{[i:]}}
    =
    \mathbf{Cw}_i^\top
    \dfrac{\partial \mathbf{\bar w}_i}{\partial\mathbf{\ddot q}_{[i:]}}$
\EndFor
\end{algorithmic}

\end{algorithm}


\section{Results}
\label{sec:results_interpretation}

All algorithms are implemented in \textsc{CasADi}~v3.7.2, while
\textsc{Pinocchio}~v3.8.0 was used for model parsing and numerical validation.
\textsc{CasADi} provides a common framework for evaluating analytical and AD-based methods under the same implementation environment while exposing
the instruction count of the algorithms' computational graphs. All analytical derivatives matched the CasADi AD reference with absolute Frobenius error below $10^{-9}$. 

\subsection{Experimental Setup}
\label{sec:experimental_setup}

We report the computational-graph instructions required to evaluate each algorithm. Since all methods are implemented within the same framework, this metric provides a consistent measurement of the graph-level computational growth.

The experimental growth function was evaluated on serial-chain multibody models ranging from $2$ to $50$ degrees of freedom (DoFs). For each contracted derivative quantity, we report both the absolute instruction count, $\boldsymbol{I(n)}$, and the instruction gap with respect to the proposed analytical formulation $\boldsymbol{\Delta I(n)}=I_{\mathrm{method}}(n)-I_{\mathrm{ours}}(n), \label{eq:instruction_gap}$
as a function of the DoFs. The compared formulations are alternative ways to compute the same contracted quantities. The testing baselines include successive applications of AD to RNEA/mRNEA, and ABA, CasADi's Hessian implementation applied to the corresponding scalar contraction, previously derived analytical formulations~\cite{ngangaAcceleratingSecondOrderDifferential2021}, and computation of the full derivative followed by contraction~\cite{carpentier_pinocchio_2019}.

For the second-order contracted inverse-dynamics derivative,
\texttt{dd\_cID}, we differentiate the analytical \texttt{d\_cID} in forward mode (\Cref{alg:ddmrnea}), yielding a \textit{forward-over-reverse} construction. Since the relevant input and output dimensions of \texttt{d\_cID} are equal, forward and reverse accumulation require the same number of directional sweeps. We therefore use forward mode as a direct extension of the existing reverse-mode analytical recursion. The dedicated Hessian construction is included as a second-order AD baseline to distinguish the cost of a Hessian-specialized computation from that of two successive generic AD operations.

Finally, we apply common-subexpression elimination (CSE) to the generated computational graphs. Among the graph-level optimizations considered, CSE yielded the largest reduction in instruction count. We therefore report results with and without CSE to distinguish improvements from eliminating redundant computation from those provided by the analytical formulation itself.

\begin{figure*}[tb]
    \centering

    \begin{subfigure}[b]{0.32\textwidth}
        \centering
        \includegraphics[width=\linewidth]
            {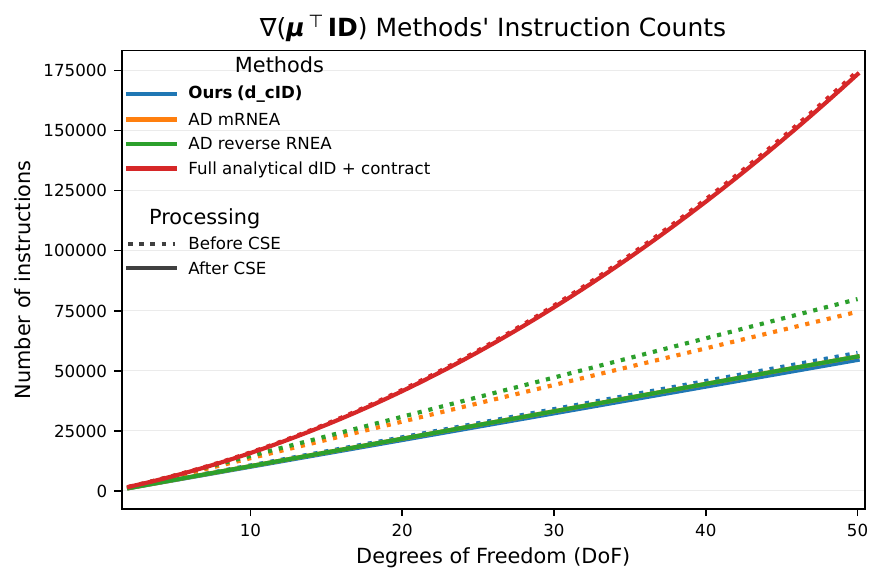}
        \phantomsubcaption
        \label{fig:instruction_d_mrnea}
    \end{subfigure}
    \hfill
    \begin{subfigure}[b]{0.32\textwidth}
        \centering
        \includegraphics[width=\linewidth]
            {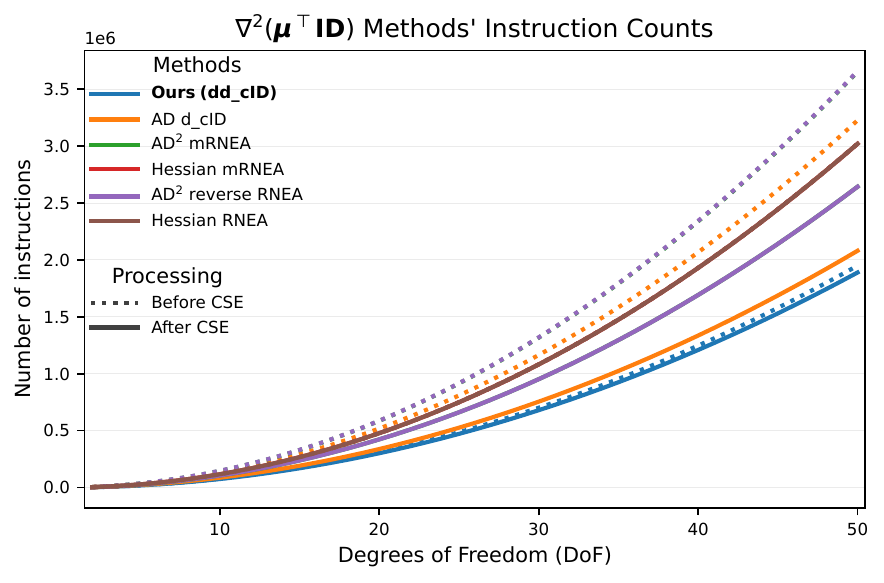}
        \phantomsubcaption
        \label{fig:instruction_dd_mrnea}
    \end{subfigure}
    \hfill
    \begin{subfigure}[b]{0.32\textwidth}
        \centering
        \includegraphics[width=\linewidth]
            {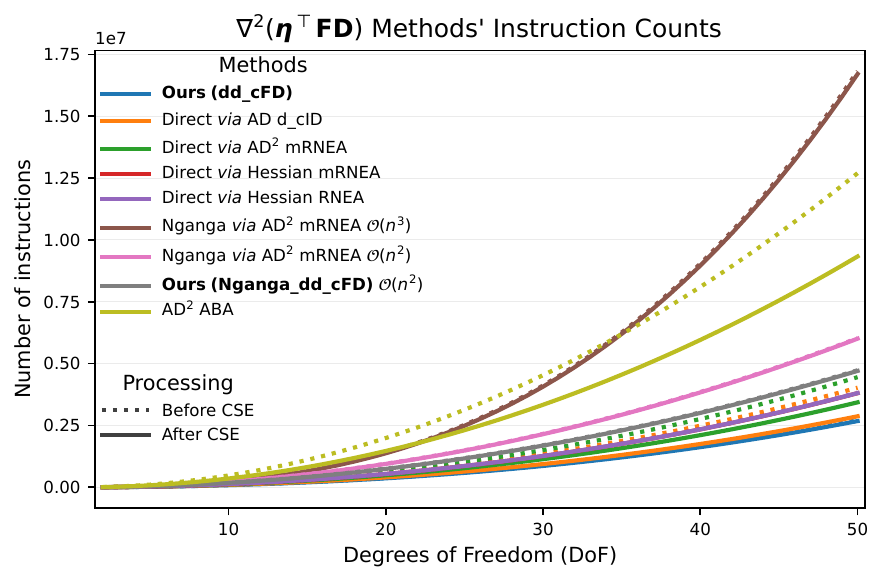}
        \phantomsubcaption
        \label{fig:instruction_dd_cfd}
    \end{subfigure}

    \vspace{-3mm}

    \begin{subfigure}[b]{0.32\textwidth}
        \centering
        \includegraphics[width=\linewidth]
            {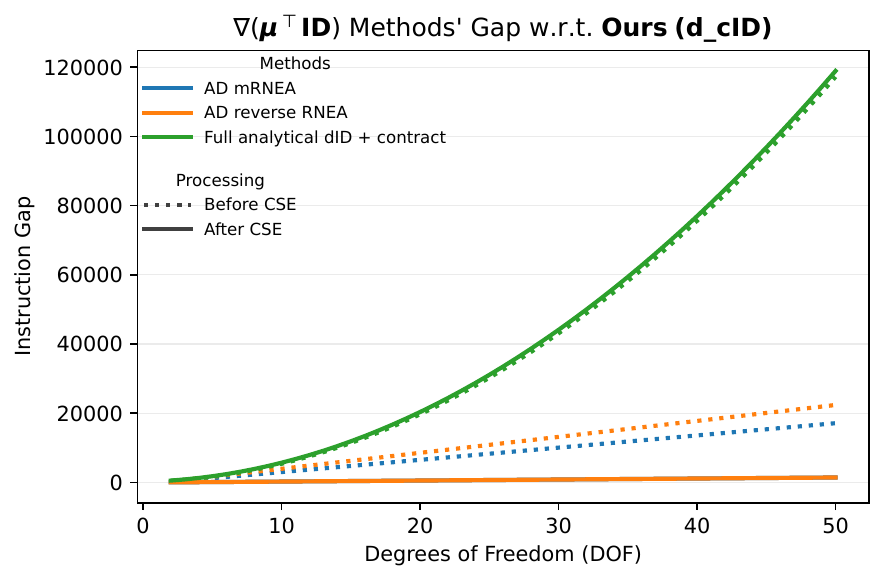}
        \phantomsubcaption
        \label{fig:gap_d_mrnea}
    \end{subfigure}
    \hfill
    \begin{subfigure}[b]{0.32\textwidth}
        \centering
        \includegraphics[width=\linewidth]
            {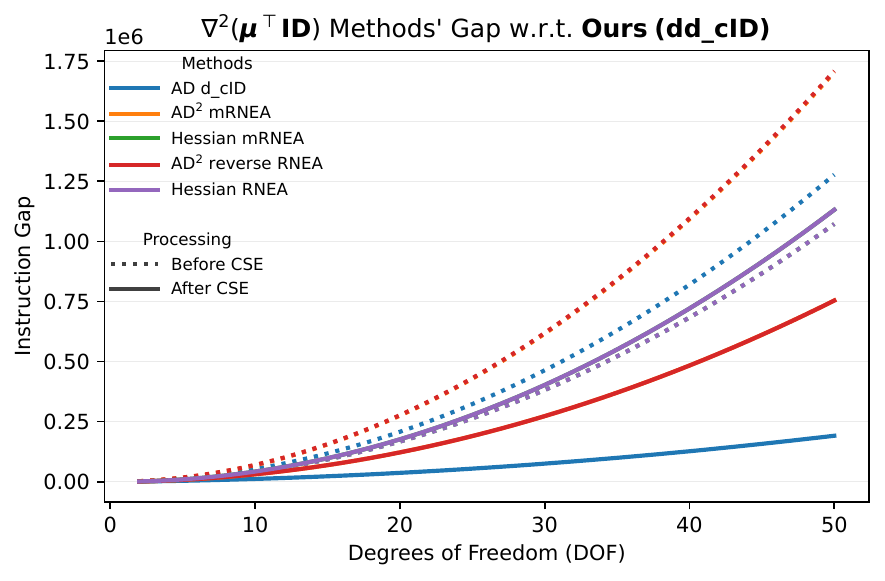}
        \phantomsubcaption
        \label{fig:gap_dd_mrnea}
    \end{subfigure}
    \hfill
    \begin{subfigure}[b]{0.32\textwidth}
        \centering
        \includegraphics[width=\linewidth]
            {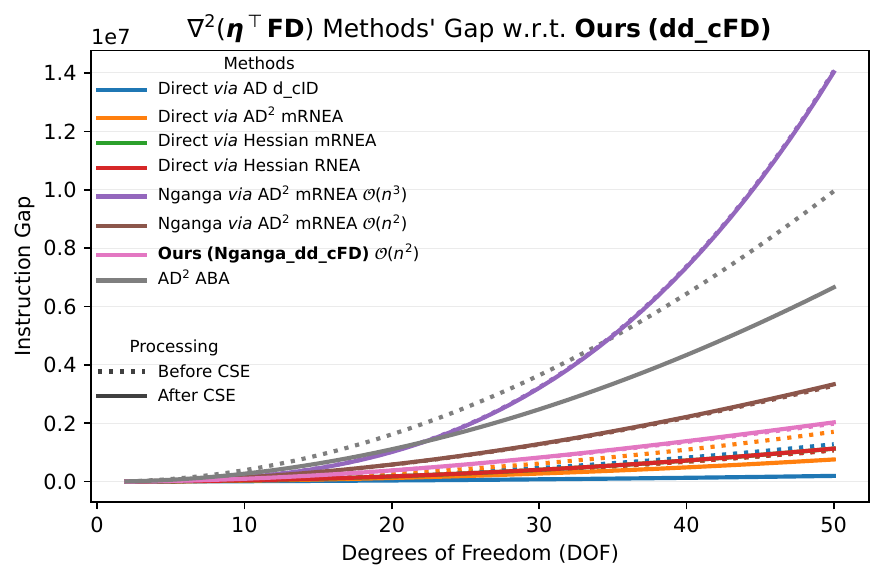}
        \phantomsubcaption
        \label{fig:gap_dd_cfd}
    \end{subfigure}

    \vspace{-6mm}

    \caption{
        \textbf{Top}: absolute instruction counts.
        \textbf{Bottom}: instruction gaps with respect to the proposed analytical
        method, before and after CSE; where Nganga $\mathcal{O}(n^3)$ is the MATLAB implementation, and Nganga $\mathcal{O}(n^2)$ is the paper's formulation both by Nganga and Wensing~\cite{ngangaAcceleratingSecondOrderDifferential2021}.
        \textit{Direct} denotes $\nabla^2(\boldsymbol{\eta}^{\top}\mathbf{FD})$ as described in~\Cref{sec:dd_c_FD_via_inverse_dynamics}.
    }
    \label{fig:instruction_growth}

    \vspace{-2mm}
\end{figure*}



\begin{table*}[!t]
\centering
\caption{Instruction-growth and instruction-gap fits:
$I(n)\approx a\cdot n^p$ and $\Delta I(n)\approx a\cdot n^p$.}
\label{tab:instruction-growth-gap-fit-constants}
\scriptsize
\setlength{\tabcolsep}{2.2pt}
\renewcommand{\arraystretch}{1.05}

\begin{minipage}[t]{0.49\textwidth}
\vspace{0pt}
\centering
\textbf{(a) Instruction growth $I(n)$}

\vspace{0.5mm}
\begin{tabularx}{\linewidth}
{@{}>{\raggedright\arraybackslash}Xrrrr@{}}

\toprule
& \multicolumn{2}{c}{Before CSE}
& \multicolumn{2}{c}{After CSE}\\
\cmidrule(lr){2-3}\cmidrule(l){4-5}
Method & $a_b$ & $p_b$ & $a_a$ & $p_a$\\
\midrule

\multicolumn{5}{@{}l}{$\boldsymbol{\nabla}(\boldsymbol{\mu}^{\top}\mathbf{ID})$} \\[0.4mm]

\quad \textit{\textbf{Ours (d\_cID)}}
& 772.594 & \textbf{1.113}
& 731.501 & 1.114\\

\quad AD mRNEA
& 932.601 & 1.134
& 748.157 & \textbf{1.115}\\

\quad Reverse AD RNEA
& 989.811 & 1.137
& 748.157 & \textbf{1.115}\\

\quad Full analytical dID + contraction
& 619.653 & \textbf{1.424}
& 605.433 & 1.428\\

\addlinespace[0.8mm]

\multicolumn{5}{@{}l}{$\boldsymbol{\nabla^2}(\boldsymbol{\mu}^{\top}\mathbf{ID})$} \\[0.4mm]

\quad AD d\_cID
& 1158.908 & 2.033
& 832.137 & \textbf{2.003}\\

\quad (Reverse AD)$^2$ RNEA
& 1282.009 & 2.040
& 924.106 & \textbf{2.040}\\

\quad AD$^2$ mRNEA
& 1269.854 & \textbf{2.042}
& 910.674 & 2.045\\

\quad \textit{\textbf{Ours (dd\_cID)}}
& 668.041 & \textbf{2.046}
& 644.767 & 2.047\\

\quad CasADi Hessian mRNEA
& 944.619 & \textbf{2.071}
& 939.272 & 2.073\\

\quad CasADi Hessian RNEA
& 944.619 & \textbf{2.071}
& 939.272 & 2.073\\

\addlinespace[0.8mm]

\multicolumn{5}{@{}l}{$\boldsymbol{\nabla^2}(\boldsymbol{\eta}^{\top}\mathbf{FD})$}\\[0.4mm]

\quad \textit{\textbf{Ours (Nganga\_dd\_cFD)}} $\mathcal{O}(n^2)$ 
& 1543.847 & \textbf{2.060}
& 1429.140 & 2.080\\

\quad Direct \textit{via} AD d\_cID
& 1225.146 & 2.064
& 854.019 & \textbf{2.064}\\

\quad Direct \textit{via} AD$^2$ mRNEA
& 1338.328 & \textbf{2.069}
& 944.284 & 2.090\\

\quad Nganga \textit{via} AD$^2$ mRNEA $\mathcal{O}(n^2)$
& 1818.882 & \textbf{2.082}
& 1727.864 & 2.096\\

\quad \textit{\textbf{Ours (dd\_cFD)}} $\mathcal{O}(n^3)$
& 739.884 & \textbf{2.090}
& 680.757 & 2.106\\

\quad Direct \textit{via} Hessian RNEA
& 1020.749 & \textbf{2.099}
& 985.798 & 2.108\\

\quad Direct \textit{via} Hessian mRNEA
& 1020.749 & \textbf{2.099}
& 978.785 & 2.110\\

\quad (Reverse AD)$^2$ ABA
& 3373.849 & 2.119
& 2581.574 & \textbf{2.107}\\

\quad Nganga \textit{via} AD$^2$ mRNEA $\mathcal{O}(n^3)$
& 719.968 & \textbf{2.549}
& 646.528 & 2.577\\

\bottomrule
\end{tabularx}
\end{minipage}%
\hfill
\begin{minipage}[t]{0.49\textwidth}
\vspace{0pt}
\centering
\textbf{(b) Instruction gap $\Delta I(n)$}

\vspace{0.5mm}
\begin{tabularx}{\linewidth}
{@{}>{\raggedright\arraybackslash}Xrrrr@{}}

\toprule
& \multicolumn{2}{c}{Before CSE}
& \multicolumn{2}{c}{After CSE}\\
\cmidrule(lr){2-3}\cmidrule(l){4-5}
Scenario & $a_b$ & $p_b$ & $a_a$ & $p_a$\\
\midrule

\multicolumn{5}{@{}l}{\textbf{\textit{d\_cID}}}\\[0.4mm]

\quad \textit{vs.} Reverse AD RNEA
& 215.536 & 1.210
& 16.639 & \textbf{1.156}\\

\quad \textit{vs.} AD mRNEA
& 158.213 & 1.222
& 16.639 & \textbf{1.156}\\

\quad \textit{vs.} Full analytical dID
+ contraction
& 94.921 & 1.799
& 106.247 & \textbf{1.773}\\
\\
\addlinespace[0.8mm]

\multicolumn{5}{@{}l}{\textbf{\textit{dd\_cID}}}\\[0.4mm]

\quad \textit{vs.} AD d\_cID
& 491.576 & 2.015
& 216.415 & \textbf{1.724}\\

\quad \textit{vs.} (Reverse AD)$^2$ RNEA
& 613.620 & 2.035
& 279.588 & \textbf{2.025}\\

\quad \textit{vs.} AD$^2$ mRNEA
& 601.730 & \textbf{2.039}
& 264.917 & 2.041\\

\quad \textit{vs.} CasADi Hessian mRNEA
& 277.736 & 2.125
& 295.765 & \textbf{2.122}\\

\quad \textit{vs.} CasADi Hessian RNEA
& 277.736 & 2.125
& 295.765 & \textbf{2.122}\\
\\
\addlinespace[0.8mm]

\multicolumn{5}{@{}l}{\textbf{\textit{dd\_cFD}}}\\[0.4mm]

\quad \textit{vs.} Direct \textit{via} AD d\_cID
& 492.125 & 2.014
& 216.798 & \textbf{1.727}\\

\quad \textit{vs.} \textit{\textbf{Ours (Nganga\_dd\_cFD)}} $\mathcal{O}(n^2)$
& 806.654 & \textbf{2.028}
& 746.590 & 2.055\\

\quad \textit{vs.} Direct \textit{via} AD$^2$ mRNEA
& 602.219 & \textbf{2.038}
& 266.005 & 2.041\\

\quad \textit{vs.} Nganga $\mathcal{O}(n^2)$
\textit{via} AD$^2$ mRNEA
& 1068.802 & \textbf{2.079}
& 1037.773 & 2.091\\

\quad \textit{vs.} (Reverse AD)$^2$ ABA
& 2609.523 & 2.129
& 1884.374 & \textbf{2.110}\\

\quad \textit{vs.} Direct \textit{via} Hessian RNEA
& 277.268 & 2.124
& 302.417 & \textbf{2.116}\\

\quad \textit{vs.} Direct \textit{via} Hessian mRNEA
& 277.268 & 2.124
& 295.297 & \textbf{2.121}\\

\quad \textit{vs.} Nganga 
\textit{via} AD$^2$ mRNEA $\mathcal{O}(n^3)$
& 258.039 & \textbf{2.777}
& 225.983 & 2.814\\
\\
\bottomrule
\end{tabularx}
\end{minipage}

\vspace{0.8mm}

\parbox{\textwidth}{\scriptsize
Subscripts $b$ and $a$ indicate \textit{before} and \textit{after} CSE.
The instruction gap is defined as
$\Delta I(n)=I_{\mathrm{method}}(n)-I_{\mathrm{ours}}(n)$.
Within each derivative group, rows are sorted by
$\min(p_b,p_a)$ for their respective fit.
Bold exponents indicate the selected minimum;
in case of equal reported exponents, the one
associated with the smaller coefficient is selected.
\textit{Direct} denotes
$\nabla^2(\boldsymbol{\eta}^{\top}\mathbf{FD})$ as described in~\Cref{sec:dd_c_FD_via_inverse_dynamics}.
Reverse AD denotes explicit reverse-mode differentiation,
whereas AD denotes the differentiation mode selected
by the automatic-differentiation tool.
AD$^2$ denotes two successive AD applications.
Hessian denotes CasADi's dedicated Hessian operator.
Full analytical dID refers to Pinocchio's
inverse-dynamics derivative~\cite{carpentier_pinocchio_2019}. Nganga $\mathcal{O}(n^3)$ is the MATLAB implementation, and Nganga $\mathcal{O}(n^2)$ is the paper's formulation both by Nganga and Wensing~\cite{ngangaAcceleratingSecondOrderDifferential2021}.
}

\par\vspace{-6mm}
\end{table*}


\subsection{Evaluation of Findings}
\label{sec:evaluation_of_findings}

Across all tested configurations, the proposed analytical algorithms provide the most efficient formulations within the three contracted-derivative categories considered: \texttt{d\_cID}, \texttt{dd\_cID}, and \texttt{dd\_cFD}/\texttt{Nganga\_dd\_cFD} (see~\Cref{fig:instruction_d_mrnea,fig:instruction_dd_mrnea,fig:instruction_dd_cfd}). CSE substantially narrows the gap for several generic AD constructions, whereas the dedicated Hessian AD formulations exhibit comparatively little change. This indicates that the effectiveness of graph-level optimization depends strongly on the computational graph generated by the underlying derivative formulation.

To quantify the improvements, we fit the instruction-growth (see~\Cref{fig:instruction_d_mrnea,fig:instruction_dd_mrnea,fig:instruction_dd_cfd}) as $I(n)\approx a\cdot n^p$, and we fit the instruction-count gap relative to the proposed analytical formulation (see~\Cref{fig:gap_d_mrnea,fig:gap_dd_mrnea,fig:gap_dd_cfd}) as $\Delta I(n)\approx a\cdot n^p$, where $n$ denotes the number of DoFs. The fitted parameters before and after applying CSE are summarized in~\Cref{tab:instruction-growth-gap-fit-constants}(a,~b).

For \texttt{d\_cID}, CSE yields the strongest convergence among alternative AD formulations. Despite different initial instruction counts, \texttt{AD mRNEA} and \texttt{Reverse AD RNEA} exhibit identical instruction-growth and gap fits after optimization, with overlapping instruction-count curves and identical graph-node counts~\Cref{fig:instruction_d_mrnea,fig:gap_d_mrnea}. This indicates that CSE removes most of implementation-level overhead distinguishing them, although the proposed analytical \texttt{d\_cID} retains a consistent advantage. Moreover, direct analytical contraction exhibits more favorable instruction-growth scaling than contracting the full analytical inverse-dynamics Jacobian.

For $\nabla^{2}(\boldsymbol{\mu}^{\top}\mathbf{ID})$, CSE substantially reduces AD instruction counts and gaps, particularly when differentiating the analytical \texttt{d\_cID}. The dedicated Hessian formulations outperform successive AD before CSE but lose this advantage afterward, which has comparatively little effect on their computational graphs~\Cref{fig:instruction_dd_mrnea,fig:gap_dd_mrnea}. Nevertheless, the proposed analytical \texttt{dd\_cID} consistently requires the fewest instructions. Similar behavior is observed for $\nabla^{2}(\boldsymbol{\eta}^{\top}\mathbf{FD})$ methods: the used AD derivative of $\nabla(\boldsymbol{\mu}^{\top}\mathbf{ID})$ benefits substantially from CSE, unlike dedicated Hessian formulations. Direct differentiation of ABA remains particularly expensive despite benefiting from CSE, whereas the formulations of Nganga and Wensing~\cite{ngangaAcceleratingSecondOrderDifferential2021} show comparatively limited reductions~\Cref{fig:instruction_dd_cfd,fig:gap_dd_cfd}.

For the contracted second-order forward dynamics, the proposed analytical \texttt{dd\_cFD} and \texttt{Nganga\_dd\_cFD} (working in $\mathcal{O}(n^2)$ by rewriting Nganga and Wensing~\cite{ngangaAcceleratingSecondOrderDifferential2021} $\nabla^{2}(\boldsymbol{\eta}^{\top}\mathbf{FD})$, with our analytical \texttt{dd\_cID}), offer complementary computational advantages. Although \texttt{dd\_cFD} has $\mathcal{O}(n^3)$ complexity, its lower overhead yields the fewest instructions over the investigated range, while the empirical growth remains close to quadratic. Conversely, \texttt{Nganga\_dd\_cFD} preserves quadratic complexity despite higher overhead, making it more suitable for sufficiently large systems.


The observed gains of \texttt{dd\_cID} can be attributed to two complementary mechanisms. The first is an \emph{algebraic reformulation}, where contractions are embedded directly into the second-order derivative of the contracted inverse dynamics. This avoids, for each partial derivative of~\Cref{eq:v_i_bar} \textit{w.r.t.} $\mathbf{u}$, explicitly forming the third-order $6\times6\times N$ tensor in~\Cref{eq:3rd_order_tensor} arising from the first term, \Cref{eq:D_1i}, and analogous intermediates from the second term, \Cref{eq:D_2i}, by directly computing the $6\times N$ contracted matrix in~\Cref{eq:Dq_contracted}. The first term requires a more elaborate process to factor out the redundancy, while the second one employs the structural sparsity induced by the spatial algebra.
The second mechanism is \emph{graph-level redundancy elimination}. Once a computational graph is generated, repeated expressions can be identified and shared through transformations such as CSE. Its effectiveness is formulation-dependent---large for several generic AD graphs but comparatively small for the dedicated Hessian graphs---and therefore should not be interpreted as a direct measure of the remaining algebraic redundancy. The proposed analytical algorithms also reduce such redundancy explicitly, for example through Hessian symmetry reconstruction of the other half of the matrix in \Cref{alg:ddmrnea}.

CSE can therefore recover substantial repeated computation in some AD-generated graphs, but it does not recover the algebraic reformulations introduced by the analytical derivation. Moreover, \Cref{tab:instruction-growth-gap-fit-constants} shows that graph optimization can alter both the fitted coefficient $a$ and empirical exponent $p$, even for methods in the same asymptotic complexity class. Asymptotic complexity in bodies or DoFs should therefore be complemented by the growth of the computational-graph instruction count for a more informative analysis.

\section{Conclusion and Discussion}
\label{sec:conclusions}

Our results highlight several complementary levels at which the computational efficiency of rigid-body dynamics derivatives can be improved. The first is the \emph{differentiation strategy}: select forward- or reverse-mode accumulation based on the required sensitivity. Reverse-mode and contraction-oriented formulations are particularly attractive when many variables or model parameters influence only a few quantities of interest, as commonly occurs in robotics, for example in system identification or optimization where we have scalar objectives. At second order, the dedicated Hessian experiments further show that the choice of differentiation procedure can substantially reduce the computational graph relative to repeated generic AD, although the proposed analytical formulations retain the lowest instruction counts over the investigated range.
The second level is the \emph{analytical formulation}. Computing a contraction rather than the complete derivative changes the underlying computational problem by eliminating derivative information that is not required. The resulting contracted recursion can then be further simplified to avoid unnecessary intermediate or redundant quantities. Our second-order inverse-dynamics derivation illustrates this point: contraction first restricts the computation to the required sensitivity, while subsequent spatial-algebra reformulations reduce its evaluation cost. For second-order forward dynamics, the direct formulation is cheaper in the tested range, while the Nganga-improved variant remains $\mathcal{O}(n^2)$. Thus, despite advances in AD and Hessian construction, further gains remain possible through analytical derivatives.

The final level is \emph{computational-graph optimization}. Once the differentiation strategy and analytical formulation have been selected, the resulting graph may still contain removable redundancy. CSE was the most effective graph transformation considered here, but its effect varies substantially across formulations: several generic AD graphs are reduced considerably, whereas the dedicated Hessian graphs change little. These levels are therefore not independent, since choices made at the differentiation and analytical stages determine the graph presented to subsequent optimization.

This hierarchy also clarifies where analytical effort is most valuable. Implementation-level repeated expressions can often be handled systematically by computational-graph optimization, whereas analytical derivations can target structural transformations that general-purpose tools do not readily recover: selecting the appropriate derivative quantity, and introducing contractions before unnecessary intermediate derivatives are formed. 
Graph optimization therefore complements rather than replaces analytical derivative design.

Finally, our experiments show that asymptotic complexity alone does not capture the computational differences between derivative formulations. Complexity analysis should therefore be complemented by measures of the computational graph evaluated, including both its size and its growth with problem dimension. Together, these perspectives provide a more complete basis for designing and evaluating efficient rigid-body dynamics derivative algorithms.

\iftoggle{showacknowledgements}{%
    \par\vspace{-1mm}
    \section*{Acknowledgements}
    \textit{This work was supported by the Engineering and Physical Sciences Research Council and a UK government partner [EP/Y013859/1]}
    \par\vspace{-3mm}

}{}




\bibliographystyle{IEEEtran}
\bibliography{IEEEabrv, bib/thesis}

\begin{thebibliography}{10}
\providecommand{\url}[1]{#1}
\csname url@samestyle\endcsname
\providecommand{\newblock}{\relax}
\providecommand{\bibinfo}[2]{#2}
\providecommand{\BIBentrySTDinterwordspacing}{\spaceskip=0pt\relax}
\providecommand{\BIBentryALTinterwordstretchfactor}{4}
\providecommand{\BIBentryALTinterwordspacing}{\spaceskip=\fontdimen2\font plus
\BIBentryALTinterwordstretchfactor\fontdimen3\font minus \fontdimen4\font\relax}
\providecommand{\BIBforeignlanguage}[2]{{%
\expandafter\ifx\csname l@#1\endcsname\relax
\typeout{** WARNING: IEEEtran.bst: No hyphenation pattern has been}%
\typeout{** loaded for the language `#1'. Using the pattern for}%
\typeout{** the default language instead.}%
\else
\language=\csname l@#1\endcsname
\fi
#2}}
\providecommand{\BIBdecl}{\relax}
\BIBdecl

\bibitem{mastalli2020crocoddyl}
C.~Mastalli \emph{et~al.}, ``Crocoddyl: An efficient and versatile framework for multi-contact optimal control,'' in \emph{IEEE Int. Conf. Rob. Autom. (ICRA)}.\hskip 1em plus 0.5em minus 0.4em\relax IEEE, 2020, pp. 2536--2542.

\bibitem{BOCK19841603}
H.~Bock and K.~Plitt, ``A multiple shooting algorithm for direct solution of optimal control problems*,'' \emph{IFAC Proceedings Volumes}, vol.~17, no.~2, pp. 1603--1608, 1984, 9th IFAC World Congress: A Bridge Between Control Science and Technology, Budapest, Hungary, 2-6 July 1984.

\bibitem{martinez2026identificationconstraintsdisturbancebayesian}
S.~Martinez, S.~Tonneau, and C.~Mastalli, ``System identification under constraints and disturbance: A bayesian estimation approach,'' 2026.

\bibitem{10924714}
S.~Martinez, R.~Griffin, and C.~Mastalli, ``Multi-contact inertial parameters estimation and localization in legged robots,'' \emph{IEEE Robot. Automat. Lett. (RA-L)}, vol.~10, no.~5, pp. 4730--4737, May 2025.

\bibitem{dinev2022differentiableoptimalcontroldifferential}
T.~Dinev \emph{et~al.}, ``Differentiable optimal control via differential dynamic programming,'' 2022.

\bibitem{frison2020_hpipm}
G.~Frison and M.~Diehl, ``\href{https://www.sciencedirect.com/science/article/pii/S2405896320303293}{HPIPM: a high-performance quadratic programming framework for model predictive control},'' in \emph{Int. Fed. of Aut. Cntrl. (IFAC)}, 2020.

\bibitem{rojas2026odynallshiftednoninteriorpointmethod}
J.~Rojas \emph{et~al.}, ``Odyn: An all-shifted non-interior-point method for quadratic programming in robotics and ai,'' 2026.

\bibitem{carpentier_pinocchio_2019}
J.~Carpentier \emph{et~al.}, ``\BIBforeignlanguage{en}{The {Pinocchio} {C}++ library : {A} fast and flexible implementation of rigid body dynamics algorithms and their analytical derivatives},'' in \emph{\BIBforeignlanguage{en}{IEEE Int. Sym. System Integration (SII)}}.\hskip 1em plus 0.5em minus 0.4em\relax Paris, France: IEEE, Jan. 2019, pp. 614--619.

\bibitem{felis2017rbdl}
M.~L. Felis, ``Rbdl: an efficient rigid-body dynamics library using recursive algorithms,'' \emph{Autom. Robots.}, vol.~41, no.~2, pp. 495--511, 2017.

\bibitem{featherstoneRigidBodyDynamics2008}
R.~Featherstone, \emph{Rigid {{Body Dynamics Algorithms}}}.\hskip 1em plus 0.5em minus 0.4em\relax Boston, MA: Springer US, 2008.

\bibitem{carpentierAnalyticalDerivativesRigid2018}
J.~Carpentier and N.~Mansard, ``Analytical {{Derivatives}} of {{Rigid Body Dynamics Algorithms}},'' in \emph{Rob.: Sci. Sys. (RSS)}.\hskip 1em plus 0.5em minus 0.4em\relax Pittsburgh, United States: Rob.: Sci. Sys. (RSS), Jun. 2018.

\bibitem{singhAnalyticalSecondOrderDerivatives2023a}
S.~Singh, R.~P. Russell, and P.~M. Wensing, ``Analytical {{Second-Order Derivatives}} of {{Rigid-Body Contact Dynamics}}: {{Application}} to {{Multi-Shooting DDP}},'' in \emph{2023 {{IEEE-RAS}} 22nd {{International Conference}} on {{Humanoid Robots}} ({{Humanoids}})}, Dec. 2023, pp. 1--8.

\bibitem{garofaloClosedFormComputation2013}
G.~Garofalo, C.~Ott, and A.~{Albu-Sch{\"a}ffer}, ``On the closed form computation of the dynamic matrices and their differentiations,'' in \emph{IEEE/RSJ Int. Conf. Intell. Rob. Sys. (IROS)}, Nov. 2013, pp. 2364--2359.

\bibitem{singhEfficientAnalyticalDerivatives2022}
S.~Singh, R.~P. Russell, and P.~M. Wensing, ``Efficient {{Analytical Derivatives}} of {{Rigid-Body Dynamics}} using {{Spatial Vector Algebra}},'' \emph{IEEE Robot. Automat. Lett. (RA-L)}, vol.~7, no.~2, pp. 1776--1783, Apr. 2022.

\bibitem{griewank2008evaluating}
A.~Griewank and A.~Walther, \emph{Evaluating derivatives: principles and techniques of algorithmic differentiation}.\hskip 1em plus 0.5em minus 0.4em\relax SIAM, 2008.

\bibitem{anderssonCasADiSoftwareFramework2019}
J.~A.~E. Andersson \emph{et~al.}, ``{{CasADi}}: A software framework for nonlinear optimization and optimal control,'' \emph{Mathematical Programming Computation}, vol.~11, no.~1, pp. 1--36, Mar. 2019.

\bibitem{cppad}
{CppAD Development Team}, ``Cppad: A package for differentiation of c++ algorithms,'' \url{https://github.com/coin-or/CppAD}, 2026, accessed April 2026.

\bibitem{callejoPerformanceAutomaticDifferentiation2014}
A.~Callejo \emph{et~al.}, ``Performance of automatic differentiation tools in the dynamic simulation of multibody systems,'' \emph{Advances in Engineering Software}, vol.~73, pp. 35--44, Jul. 2014.

\bibitem{giftthalerAutomaticDifferentiationRigid2017}
M.~Giftthaler \emph{et~al.}, ``Automatic differentiation of rigid body dynamics for optimal control and estimation,'' \emph{Advanced Robotics}, vol.~31, no.~22, pp. 1225--1237, Nov. 2017.

\bibitem{astudilloMixedUseAnalytical2021}
A.~Astudillo \emph{et~al.}, ``Mixed {{Use}} of {{Analytical Derivatives}} and {{Algorithmic Differentiation}} for {{NMPC}} of {{Robot Manipulators}}⁎,'' \emph{IFAC-PapersOnLine}, vol.~54, no.~20, pp. 78--83, Jan. 2021.

\bibitem{jacobsonNewSecondorderFirstorder1968}
D.~H. Jacobson, ``New second-order and first-order algorithms for determining optimal control: {{A}} differential dynamic programming approach,'' \emph{J. Optim. Theory Appl}, vol.~2, no.~6, pp. 411--440, Nov. 1968.

\bibitem{ngangaAcceleratingSecondOrderDifferential2021}
J.~N. Nganga and P.~M. Wensing, ``Accelerating {{Second-Order Differential Dynamic Programming}} for {{Rigid-Body Systems}},'' \emph{IEEE Robot. Automat. Lett. (RA-L)}, vol.~6, no.~4, pp. 7659--7666, Oct. 2021.

\bibitem{ngangaAcceleratingHybridSystems2023a}
------, ``Accelerating {{Hybrid Systems Differential Dynamic Programming}},'' \emph{ASME Letters in Dynamic Systems and Control}, vol.~3, no. 011002, Feb. 2023.

\bibitem{wensing2022optimizationbasedcontroldynamiclegged}
P.~M. Wensing \emph{et~al.}, ``Optimization-based control for dynamic legged robots,'' 2022.

\bibitem{sathyaEfficientEfficientAlgorithmsWholeBody2025}
A.~S. Sathya \emph{et~al.}, ``Efficient~{{Algorithms}} for~{{Whole-Body}} and~{{Second-Order Robot Trajectory~Optimization}},'' in \emph{Nonlinear and {{Constrained Control}}: {{Applications}}, {{Synergies}}, {{Challenges}} and {{Opportunities}}}, E.~Garone, I.~Kolmanovsky, and T.~W. Nguyen, Eds.\hskip 1em plus 0.5em minus 0.4em\relax Cham: Springer Nature Switzerland, 2025, pp. 379--406.

\bibitem{dinevDifferentiableOptimalControl2022a}
T.~Dinev \emph{et~al.}, ``Differentiable {{Optimal Control}} via {{Differential Dynamic Programming}},'' Sep. 2022.

\bibitem{singhAnalyticalSecondOrderPartial2022}
S.~Singh, R.~P. Russell, and P.~M. Wensing, ``Analytical {{Second-Order Partial Derivatives}} of {{Rigid-Body Inverse Dynamics}},'' Aug. 2022.

\bibitem{singhSecondOrderDerivativesRigidBody2024}
------, ``On {{Second-Order Derivatives}} of {{Rigid-Body Dynamics}}: {{Theory}} and {{Implementation}},'' \emph{IEEE Trans. Robot. (T-RO)}, vol.~40, pp. 2233--2253, 2024.

\bibitem{casadiCSE38}
{CasADi Developers}, ``Casadi: Changes from version 3.7.0 to 3.8.0,'' \url{https://github.com/casadi/casadi/wiki/Changes-v3.7.0-to-v3.8.0}, accessed: 2026-08-30.

\bibitem{casadiCSE36}
------, ``Casadi: Changes from version 3.5.0 to 3.6.0,'' \url{https://github.com/casadi/casadi/wiki/Changes-v3.5.0-to-v3.6.0}, accessed: 2026-08-24.

\end{thebibliography}
%




\end{document}